\documentclass[letterpaper]{article} 
\usepackage{aaai2027}  
\usepackage[hyphens]{url}  
\usepackage{graphicx} 
\usepackage{natbib}  
\usepackage{caption} 
\usepackage{algorithm}
\usepackage{algorithmic}

\usepackage{newfloat}
\usepackage{listings}
\DeclareCaptionStyle{ruled}{labelfont=normalfont,labelsep=colon,strut=off} 
\floatstyle{ruled}
\newfloat{listing}{tb}{lst}{}
\floatname{listing}{Listing}

\usepackage{booktabs}
\usepackage{multirow}
\usepackage{amsmath}
\usepackage{subfigure}
\usepackage{bm}
\usepackage{amssymb}

\usepackage{array,booktabs,multirow,graphicx,makecell,subcaption}
\usepackage[table]{xcolor}
\usepackage{tikz}

\DeclareRobustCommand{\modfilled}[1]{%
  \tikz[baseline=(X.base)]\node[
    circle,
    fill=white,
    draw=black,
    minimum size=3.55mm,
    inner sep=0pt,
    outer sep=0pt,
    font=\scriptsize
  ] (X) {\strut #1};%
}

\DeclareRobustCommand{\modempty}[1]{%
  \tikz[baseline=(X.base)]\node[
    circle,
    draw=black,
    dashed,
    minimum size=3.55mm,
    inner sep=0pt,
    outer sep=0pt,
    font=\scriptsize
  ] (X) {\strut #1};%
}

\DeclareRobustCommand{\modstate}[2]{%
  \ifnum#2=1\relax
    \modfilled{#1}%
  \else
    \modempty{#1}%
  \fi
}

\DeclareRobustCommand{\modpairraw}[4]{%
  \makecell[c]{%
    \modstate{#1}{#2}\hspace{0.55mm}\modstate{#3}{#4}%
  }%
}

\newcommand{\headerpair}[4]{%
  \raisebox{0.35ex}{\modpairraw{#1}{#2}{#3}{#4}}%
}

\newcommand{\IAImgOnly}{\headerpair{I}{1}{A}{0}}
\newcommand{\IAAudOnly}{\headerpair{I}{0}{A}{1}}
\newcommand{\IABoth}{\headerpair{I}{1}{A}{1}}

\newcommand{\TITextOnly}{\headerpair{T}{1}{I}{0}}
\newcommand{\TIImgOnly}{\headerpair{T}{0}{I}{1}}
\newcommand{\TIBoth}{\headerpair{T}{1}{I}{1}}

\newcommand{\na}{--}

\title{ImIBR: Inter-modal Information Bottleneck Reconstruction Framework for Robust Multimodal Learning with Incomplete Modalities}
\author{
    Shiqin Han\textsuperscript{\rm 1},
    Yuxia Lin\textsuperscript{\rm 2},
    Haifeng Hu\textsuperscript{\rm 3},
    Sijie Mai\textsuperscript{\rm 2}\corresponding,
    Huiyan Luo\textsuperscript{\rm 1}\corresponding
}
\affiliations{
    \textsuperscript{\rm 1}Sun Yat-sen University Cancer Center, Guangzhou 510060, China\\
    \textsuperscript{\rm 2}School of Computer Science, South China Normal University, Guangzhou 510631, China\\
    \textsuperscript{\rm 3}School of Electronics and Information Technology, Sun Yat-sen University, Guangzhou 510006, China\\

    hanshq5@mail2.sysu.edu.cn,
    sijiemai@m.scnu.edu.cn,
    luohy@sysucc.org.cn
}

\begin{document}

\maketitle

\begin{abstract}
Multimodal learning has achieved remarkable success by integrating complementary information from diverse modalities. However, in real-world scenarios, multimodal data are often missing due to sensor failures, data corruption, severely degrading model performance. 
Existing methods merely focus on synthesizing the missing modality from the available modalities, without adopting inter-modal mutual information for modality reconstruction.
To tackle this limitation, we propose an innovative \textbf{Inter-modal Information Bottleneck Reconstruction (ImIBR)} framework that leverages inter-modal information bottleneck as a principled objective to guide robust multimodal learning under modality missing scenarios. Unlike conventional reconstruction-based methods, ImIBR pairs each missing modality with each complete modality, treats each pair as a group, and generates a corresponding information vector for missing modality reconstruction. Specifically, with the dual mutual information constraint, we can obtain a latent representation which contains the essential information for reconstructing the missing modality without introducing extra redundancy, thus facilitating the reconstruction process.
For each missing modality, we adopt Query Transformer for reconstruction. Extensive experiments on 5 multimodal datasets demonstrate the superior performance on ImIBR in both complete and diverse incomplete scenarios. 
\end{abstract}


\section{Introduction}
\begin{figure}[t]
\centering
\includegraphics[width=0.4\textwidth]{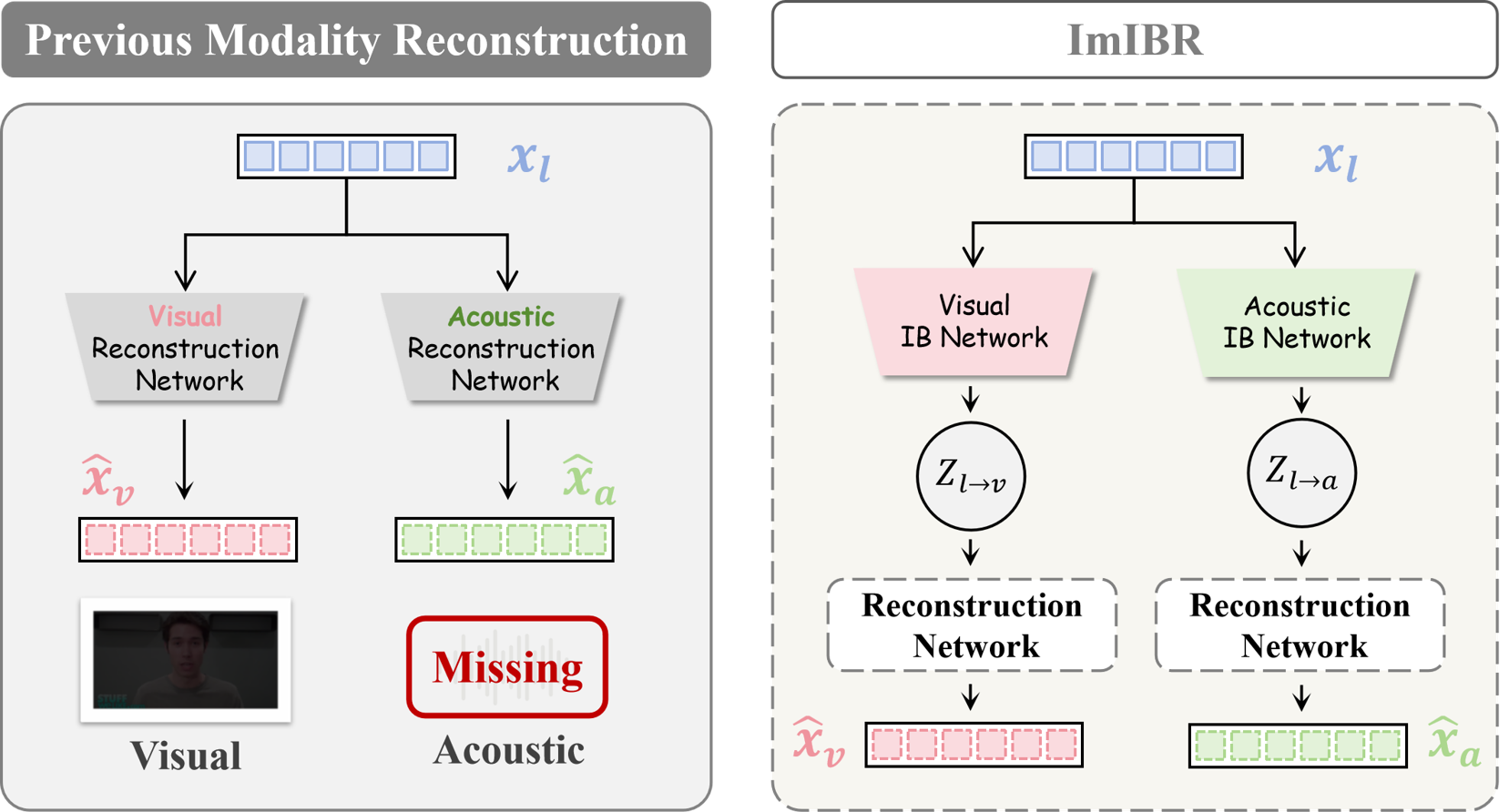}
\caption{Comparison between conventional reconstruction and our ImIBR. Conventional methods directly synthesize missing modalities from available ones, whereas our method employs inter-modal information bottleneck to generate information representation for reconstruction.}
\label{fig:intro}
\vspace{-0.3cm}
\end{figure}

By aligning and integrating signals from different modalities, multimodal models are capable of capturing richer and more nuanced semantic correlations that reside across modalities \cite{baltruvsaitis2018multimodal}. However, the practical deployment of these models is frequently challenged by missing modalities, a pervasive issue that typically arises from sensor failures, data transmission loss, privacy constraints, or resource-limited recording environments \cite{wudeep,ma2022multimodal,choi2026preventing}. The absence of certain modalities severely compromises the inherent complementarity among modalities, reduces the richness of available information, and consequently undermines model performance and robustness. As illustrated in Fig.~\ref{fig:intro}, we demonstrate the different between previous modality reconstruction methods and our ImIBR.

To address this challenge, existing approaches generally fall into two categories \cite{wudeep,baltruvsaitis2018multimodal}. Early studies typically adopt recovery-based methods, including generative approaches (e.g., generative adversarial networks (GANs), variational autoencoders (VAEs), or diffusion models) and latent-space modality completion, to directly synthesize the missing modality data from the available ones. \cite{isola2017image,zhu2017unpaired,dai2025unbiased,qiu2025multimodal}.
While these methods are capable of generating perceptually plausible raw data, their optimization objectives
fail to explicitly capture the underlying semantic relationships across modalities. 
In recent years, research on incomplete modalities has increasingly focused on advanced representation learning to improve model generalization under modality missing \cite{ma2022multimodal,reza2024robust,mai2026learning}.
Although these approaches have achieved promising progress, they largely overlook a more fundamental question: How can we extract information from the available modalities so as to maximally preserve the target-specific information of the missing modality while avoiding the introduction of irrelevant noise and simultaneously retain cross-modal complementary cues? There remains a lack of a unified strategy specifically designed to address this challenge.

To tackle this challenge, we propose an innovative framework which named Inter-modal Information Bottleneck Reconstruction (ImIBR), addressing the missing-modality problem from an information-theoretic perspective. Core idea in our paper is to leverage inter-modal information bottleneck as a principled objective to guide both the extraction and reconstruction of missing modality information. Unlike conventional methods that indiscriminately propagate information from available modalities to missing ones, ImIBR explicitly distinguishes between useful, target-relevant information and task-irrelevant noise or redundancies that may be smuggled from observed modalities.

Specifically, ImIBR adopts the following strategy. For each missing modality, we pair it with each available complete modality, treating each pair as an independent group. For every group, we generate a dedicated information vector that encodes the information required to extract the target missing modality from the corresponding complete modality. To ensure that these information vectors are minimal sufficient representations, we impose a dual mutual information constraint during training. On one hand, the vector is regularized to maximize its mutual information with the ground-truth missing modality, encouraging it to preserve the authentic semantic content of the missing data. On the other hand, the vector is regularized to minimize its mutual information with other complete modalities, thereby suppressing the injection of modality-specific noise or redundant information irrelevant to the target. This dual constraint drives the information vectors to maximally extract the compact, target-relevant information needed for reconstruction.


For reconstruction, all available information features are concatenated along the sequence dimension and generated to a unified sequence of information vectors, which is subsequently fed into Query Transformer (QT). With the capability of handling variable-length sequences, the QT employs learnable queries to capture target-relevant information and recover the missing modality feature.

We evaluate ImIBR on multiple multimodal benchmarks across diverse downstream tasks, subjecting it to various missing patterns. Extensive experimental results demonstrate that ImIBR consistently delivers superior accuracy and robustness in both complete and diverse incomplete scenarios. Ablation studies further validate the indispensability of both the maximization and minimization constraints.

Overall, our main contributions are threefold:

\begin{itemize}

\item We propose ImIBR, an innovative framework for robust multimodal learning in both complete and diverse incomplete scenarios, centered on inter-modal information bottleneck as a principled optimization objective.
\item We introduce a dual information bottleneck constraint that simultaneously retain minimal sufficient features of the ground-truth missing modality and suppress contamination from task-irrelevant information in other modalities, enabling compact, target-relevant information extraction.
\item Our ImIBR framework is task-agnostic and readily extensible to a wide range of multimodal tasks, achieving consistent performance improvements across diverse missing scenarios and benchmarks, which validates its broad applicability and robustness.

\end{itemize}

\section{Related Work}

\subsection{Multimodal learning with Incomplete Modality}

Existing approaches for handling modality incompleteness mainly fall into two paradigms: 
\textbf{(1) Generative Approaches.} 
Early methods rely on generative models such as VAEs and GANs to directly reconstruct modality features \cite{cohen2023joint,wu2020multimodal}.
Recent studies have further incorporated diffusion models and retrieval-augmented mechanisms to improve generation quality. For instance, 
Knowledge Bridger \cite{ke2025knowledge} exploits knowledge from large-scale pre-trained models to infer missing modality features from available modalities. 
$\gamma$-CRD \cite{dai2025gamma} combines retrieval and diffusion generation to improve the reliability of missing modality reconstruction.
However, most methods simply propagate information from observed to missing modalities, overlooking the modality‑specific invariant features.
\textbf{(2) Advanced Representation Learning.} Methods which aims to extract advanced representations from multimodal data that are robust to modality variations, enabling stable inference even when certain modalities are missing \cite{chen2025i3}. 
For instance, ANGA \cite{guan2026anchor} introduces anchors to align gradients from incomplete and complete modality settings, guiding consistent optimization across different missing patterns. 
CyIN \cite{lincyin} learns a latent space preserving both shared and modality-specific information through cyclic consistency, enabling robust inference under missing modalities.
Despite these approaches, most approaches without explicitly distinguishing between useful, target-relevant information and task-irrelevant noise that may be smuggled from observed modalities.

\subsection{Mutual Information in Multimodal Task}

Early multimodal contrastive learning leverages the InfoNCE lower bound to maximize mutual information (MI), facilitating cross-modal representation alignment \cite{radford2021learning}. However, recent studies \cite{almudevar2025aligning} have pointed out that naively maximizing MI tends to retain substantial modality-specific noise, leading to the alignment degradation problem. To mitigate this limitation, a line of work incorporates the Information Bottleneck (IB) principle to constrain representation capacity \cite{CaMIB,MIB}, filtering out task-irrelevant noise while preserving task-relevant information. 
OMIB \cite{wu2025learning} derives optimal regularization bounds for multimodal IB, enabling adaptive information compression. CyIN \cite{lincyin} learns a cyclic informative latent space with token- and label-level IB to suppress spurious information during missing-modality reconstruction.
Another line of research leverages MI regularization to disentangle shared features from modality-private features \cite{hazarika2020misa}. However, most MI optimization schemes presume that the modality set remains complete during both training and testing \cite{zhuang2025tmdc}. When modality missing occurs, the missing mechanism alters the original data distribution, directly causing systematic bias in MI estimation. ICYM2I \cite{choi2025icym2i} theoretically confirms the existence of such bias; RECAP \cite{huang2026recovering} and AOEPT \cite{langaoept} propose tailored MI factorization strategies and evaluation metrics specifically designed for incomplete multimodal scenarios.
However, existing MI-based methods predominantly focus on maximizing MI between modalities to enhance alignment or fusion, but rarely using MI as an explicit regularizer for feature reconstruction.


Different from previous work, we propose ImIBR, an innovative framework that introduces a dual MI constraint: maximizing the MI between the learned information vector and the ground-truth missing modality to preserve authentic missing information, while simultaneously minimizing the MI between the information vector and other observed modalities to suppress task-irrelevant noise. 
Our work providing a principled solution to achieve sufficient reconstruction of the missing modality in incomplete multimodal learning.

\begin{figure*}[t]
\centering
\includegraphics[width=0.9\textwidth]{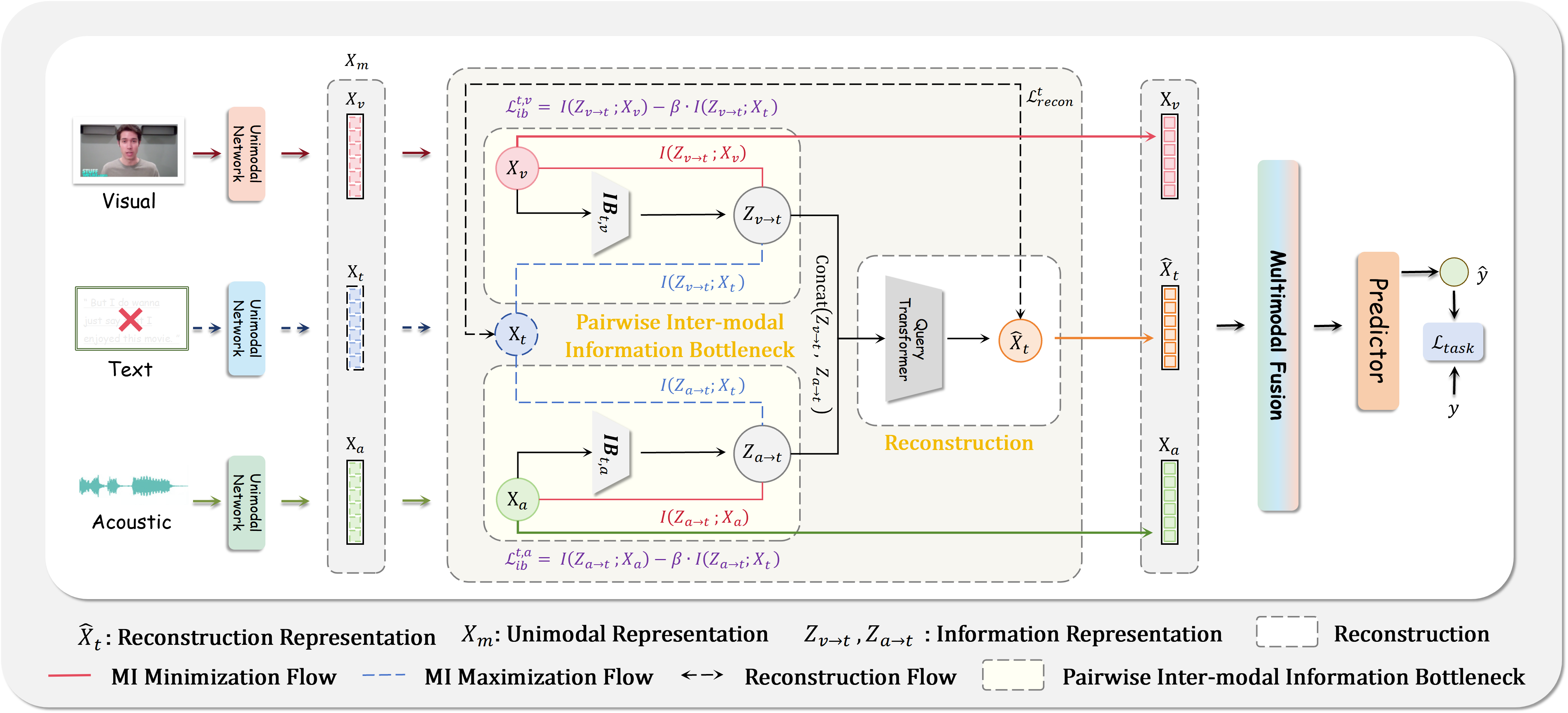}
\caption{\textbf{Overview of ImIBR in a representative trimodal setting with the language modality missing.} The available visual and acoustic
representations are first processed by pairwise inter-modal information
bottlenecks to obtain $Z_{v\rightarrow l}$ and $Z_{a\rightarrow l}$.
These information representations are then combined to reconstruct
$\widehat{X}_l$, which is fused with the available modalities for final
prediction. The target representation $X_l$ is used only for training
supervision.}
\label{fig:main}
\vspace{-0.3cm}
\end{figure*}

\section{Methodology}
In this section, we describe our ImIBR in detail. ImIBR is evaluated on 3 multimodal tasks, i.e. Multimodal Affective Computing (MAC), Movie Genre Classification (MGC), and Handwritten Digit Classification (HDC). The MAC experiments include Multimodal Sentiment Analysis (MSA) on CMU-MOSI and CMU-MOSEI, and Multimodal Emotion Recognition (MER) on IEMOCAP. Each MAC sample contains three modalities, namely language ($l$), visual ($v$), and
acoustic ($a$). For MGC, each sample contains text and image modalities, whereas each HDC sample contains image and audio modalities. The pipeline is illustrated in Fig.~\ref{fig:main}.

\subsection{Problem Formulation}
Let $\mathcal{M}$ denote the complete modality set. For each modality
$m\in\mathcal{M}$, the input sequence is denoted by
$\bm{U}_m\in\mathbb{R}^{T_m\times d_m}$, where $T_m$ and $d_m$
represent the sequence length and input feature dimensionality,
respectively. Under a given missing pattern, let
$\mathcal{O}\subseteq\mathcal{M}$ denote the set of available
modalities and let $\mathcal{S}=\mathcal{M}\setminus\mathcal{O}$
denote the set of missing modalities. Given a
training dataset $\mathcal{D}=\{(\{\bm{U}_m^i\}_{m\in\mathcal{M}},y^i)\}_{i=1}^{N}$,
the goal is to learn a model $\mathcal{M}_{\phi}$ that predicts
$\widehat{y}^{i}
=
\mathcal{M}_{\phi}
(\{\bm{U}_m^i\}_{m\in\mathcal{O}})$, where $\phi$ denotes the learnable parameters. For MSA, $y^i$ denotes a continuous sentiment score. For MER and HDC, it
is a single-label class, whereas for MGC, it is a multi-label target. For notational simplicity, the sample index $i$ is omitted in the following subsections.



\subsection{Model Pipeline}

\paragraph{\textbf{Unimodal Networks.}} Each modality is processed by a modality-specific encoder: $\bm{X}_m
=
F_m
\left(
\bm{U}_m;\theta_m
\right)
\in\mathbb{R}^{d}$, where \(d\) is the shared feature dimensionality. Due to space limitations, the details of the unimodal networks are provided in the Appendix.

\paragraph{\textbf{Pairwise Inter-modal Information Bottleneck.}} 
Directly conditioning the reconstruction on an available modality is prone to retain source-specific information that is not associated with the
missing target modality. Guided by the information bottleneck \citep{tishby2000information}  principle, ImIBR therefore formulate an inter-modal information bottleneck for each source available modality and target missing modality pair $(o,s)$, where $o\in\mathcal{O}$, $s\in\mathcal{S}$, and
$o\neq s$.

The information bottleneck encoder is parameterized as a diagonal Gaussian:
\begin{equation}
q_{\psi_{o\rightarrow s}}
\left(
\bm{Z}\mid\bm{X}_o
\right)
=
\mathcal{N}
\left(
\bm{\mu}_{o\rightarrow s},
\operatorname{diag}
\left(
\bm{\sigma}_{o\rightarrow s}^{2}
\right)
\right),
\end{equation}
where $\bm{\mu}_{o\rightarrow s}$ and $\bm{\sigma}_{o\rightarrow s}$ are predicted from $\bm{X}_o$. Subsequently, the latent information representation is sampled using the reparameterization trick:
\begin{equation}
\bm{Z}_{o\rightarrow s}
=
\bm{\mu}_{o\rightarrow s}
+
\bm{\sigma}_{o\rightarrow s}\odot\bm{\epsilon},
\qquad
\bm{\epsilon}\sim\mathcal{N}(0,\mathbf{I}).
\end{equation}

Ideally, $\bm{Z}_{o\rightarrow s}$ should retain the information in
$\bm{X}_o$ that is associated with $\bm{X}_s$, while avoiding an
indiscriminate retention of source information. We therefore minimize
\begin{equation}
\mathcal{J}_{\mathrm{IB}}^{o\rightarrow s}
=
I
\left(
\bm{X}_o;\bm{Z}_{o\rightarrow s}
\right)
-
\beta
I
\left(
\bm{Z}_{o\rightarrow s};\bm{X}_s
\right),
\label{eq:pairwise_ib_objective}
\end{equation}
where $\beta\geq 0$ controls the relative strength of
target- relevant information preservation.
Since the two mutual information terms in
Eq.~\eqref{eq:pairwise_ib_objective}  are intractable, we optimize
their variational bounds. Following the variational information
bottleneck \citep{alemi2017deep}, the source-information term is
upper-bounded by
\begin{equation}
\begin{aligned}
I
\left(
\bm{X}_o;\bm{Z}_{o\rightarrow s}
\right)
\leq
\mathcal{L}_{\mathrm{KL}}^{o\rightarrow s}
={}&
\mathbb{E}_{p(\bm{X}_o)}
\Big[
D_{\mathrm{KL}}
\big(
q_{\psi_{o\rightarrow s}}
(\bm{Z}\mid\bm{X}_o)
\\
&\qquad\qquad
\|\,r(\bm{Z})
\big)
\Big],
\end{aligned}
\label{eq:mi_upper}
\end{equation}
where the variational prior $r(\bm{Z})$ is set to the standard Gaussian distribution
$\mathcal{N}(0,I)$.  The detailed derivation of
Eq.~\eqref{eq:mi_upper} is provided in the Appendix.
To preserve target-relevant information, we use the matched pair
$(\bm{Z}_{o\rightarrow s}^{(i)},\bm{X}_s^{(i)})$ as a positive pair
and the remaining target representations in the mini-batch as
negative samples, defining the InfoNCE loss as
\begin{equation}
\begin{aligned}
\mathcal{L}_{\mathrm{InfoNCE}}^{o\rightarrow s}
=
-\frac{1}{B}
\sum_{i=1}^{B}
\log
\frac{
\exp
\left(
\operatorname{sim}
(\bm{Z}_{o\rightarrow s}^{(i)},\bm{X}_s^{(i)})/\tau
\right)
}{
\displaystyle
\sum_{j=1}^{B}
\exp
\left(
\operatorname{sim}
(\bm{Z}_{o\rightarrow s}^{(i)},\bm{X}_s^{(j)})/\tau
\right)
},
\end{aligned}
\label{eq:infonce}
\end{equation}
where $B$ is the mini-batch size, $\tau$ is the temperature set to 1, and
$\operatorname{sim}(\cdot,\cdot)$ denotes cosine similarity computed
in a shared contrastive space. Under the standard InfoNCE sampling
scheme, we have
\begin{equation}
I
\left(
\bm{Z}_{o\rightarrow s};\bm{X}_s
\right)
\geq
\log B
-
\mathcal{L}_{\mathrm{InfoNCE}}^{o\rightarrow s}.
\label{eq:mi_lower}
\end{equation}

The derivations of Eqs.~\eqref{eq:mi_lower} are provided in the Appendix. After omitting the
constant $\beta\log B$, the tractable pairwise objective is
\begin{equation}
\mathcal{L}_{\mathrm{IB}}^{o\rightarrow s}
=
\mathcal{L}_{\mathrm{KL}}^{o\rightarrow s}
+
\beta
\mathcal{L}_{\mathrm{InfoNCE}}^{o\rightarrow s}.
\label{eq:pair_ib}
\end{equation}

\paragraph{\textbf{Reconstruction.}} For each missing target modality $s$, ImIBR collects the information
representations extracted from all available modalities. Let
$K=|\mathcal{O}|$ denote the number of available source modalities. The inputs to
the reconstruction module are formed as
\begin{equation}
\bm{H}_s
=
\operatorname{Concat}_{o\in\mathcal{O}}
\bm{Z}_{o\rightarrow s} \in\mathbb{R}^{K \times d},
\label{eq:information_aggregation}
\end{equation}
where $\bm{H}_s$ denotes the sequence of information vectors. 
A modality-specific Query Transformer (QT) \cite{li2023blip} is then utilized to reconstruct the missing features:
\begin{equation}
\widehat{\bm{X}}_s
=
\operatorname{QT}_s
\left(
\bm{Q}_s,\bm{H}_s
\right) \in\mathbb{R}^{d},
\label{eq:reconstruction}
\end{equation}
where $\bm{Q}_s$ denotes the learnable query parameters associated
with modality $s$. When multiple modalities are missing,
Eq.~\eqref{eq:reconstruction} is applied independently to each target modality.
Since QT can process arbitrary-length sequences, it recovers the missing modality feature from input information vectors $\bm{H}_s$, providing flexibility and adaptability to varying inputs.

\begin{table*}
\centering
\small
 \resizebox{1.99\columnwidth}{!}{\begin{tabular}{c|c|c|c|c|c|c|c|c|c|c|c}
  \noalign{\hrule height 1pt} 
 &  & \multicolumn{5}{c|}{CMU-MOSI} & \multicolumn{5}{c}{CMU-MOSEI}  \\
 \cline{3-12}
\multirow{-2}{*}{Model} & \multirow{-2}{*}{Venue} & Acc7$\uparrow$  & Acc2$\uparrow$ & F1$\uparrow$ & MAE$\downarrow$ & Corr$\uparrow$ & Acc7$\uparrow$  & Acc2$\uparrow$ & F1$\uparrow$ & MAE$\downarrow$ & Corr$\uparrow$\\
\hline \hline
C-MIB \cite{MIB} & TMM 2023  &  47.7 &   87.8 &  87.8  & 0.662  & 0.835  & 52.7 &  86.9  & 86.8 & 0.542  &  0.784\\
ITHP \cite{ithp}  & ICLR 2024  &  47.7 &  88.5 &  \underline{88.5}  & 0.663  & \underline{0.856}  & 52.2  & 87.1  & 87.1 &  0.550 & 0.792 \\
Multimodal Boosting \cite{10224356}  & TMM 2024  & \underline{49.1}  &  88.5 & 88.4  &  \underline{0.634} & 0.855  & 54.0  &  86.5 & 86.5 & 0.523  & 0.779 \\
Diffusion Bridge \cite{lee2025diffusion}  & CVPR 2025  & 47.3 & 86.9 & 86.8 & 0.649 & 0.839 & 53.1 & 87.1 & 87.0 & 0.531 & 0.800 \\
GSCon \cite{shi2025gradient} & TIP 2025  & 45.7  & 88.1  &  88.0  &  0.696 & 0.832  & 50.8  & 87.4  & 87.4 & 0.561& 0.750 \\
CyIN \cite{lincyin} & NeurIPS 2025  & 46.1 & \underline{88.6} & \underline{88.5} & 0.660 & 0.846 & \underline{54.6} & \underline{87.7} & \underline{87.7} & 0.511 & \underline{0.812} \\
DecAlign \cite{qian2026decalign} & ICLR 2026  & 40.9  & 86.7  &  86.3  &  0.749 & 0.790  & 52.8  & 87.0  & 86.8 & 0.534 & 0.791 \\
PMRL \cite{liu2026principled} & TPAMI 2026  & 45.2  & 87.3  &  87.4  &  0.706 & 0.827  & 53.1  & 87.6  & 87.5 & \underline{0.509} & 0.752 \\
    \hline
    ImIBR& -   & \textbf{50.7}  &   \textbf{90.5} &  \textbf{90.5}  &  \textbf{0.585} & \textbf{0.874}  &  \textbf{56.0} &  \textbf{88.0} &   \textbf{88.0} & \textbf{0.481}  &  \textbf{0.819} \\
    \noalign{\hrule height 1pt} 
     \end{tabular}}
     \caption{ \label{tab:msa}Results on CMU-MOSI and CMU-MOSEI under the Complete Modality setting, with DeBERTa adopted as the language encoder. 
     The best performance is highlighted in \textbf{bold}, and the second-best performance is indicated with underlines.
 }
     \vspace{-0.2cm}
\end{table*}%

\begin{figure*}[t]
    \centering
    \subfigure[$\mathcal{L}_{\text{recon}}$ Weight $\alpha$ (Acc2)]{%
        \centering
        \includegraphics[width=0.23\textwidth]{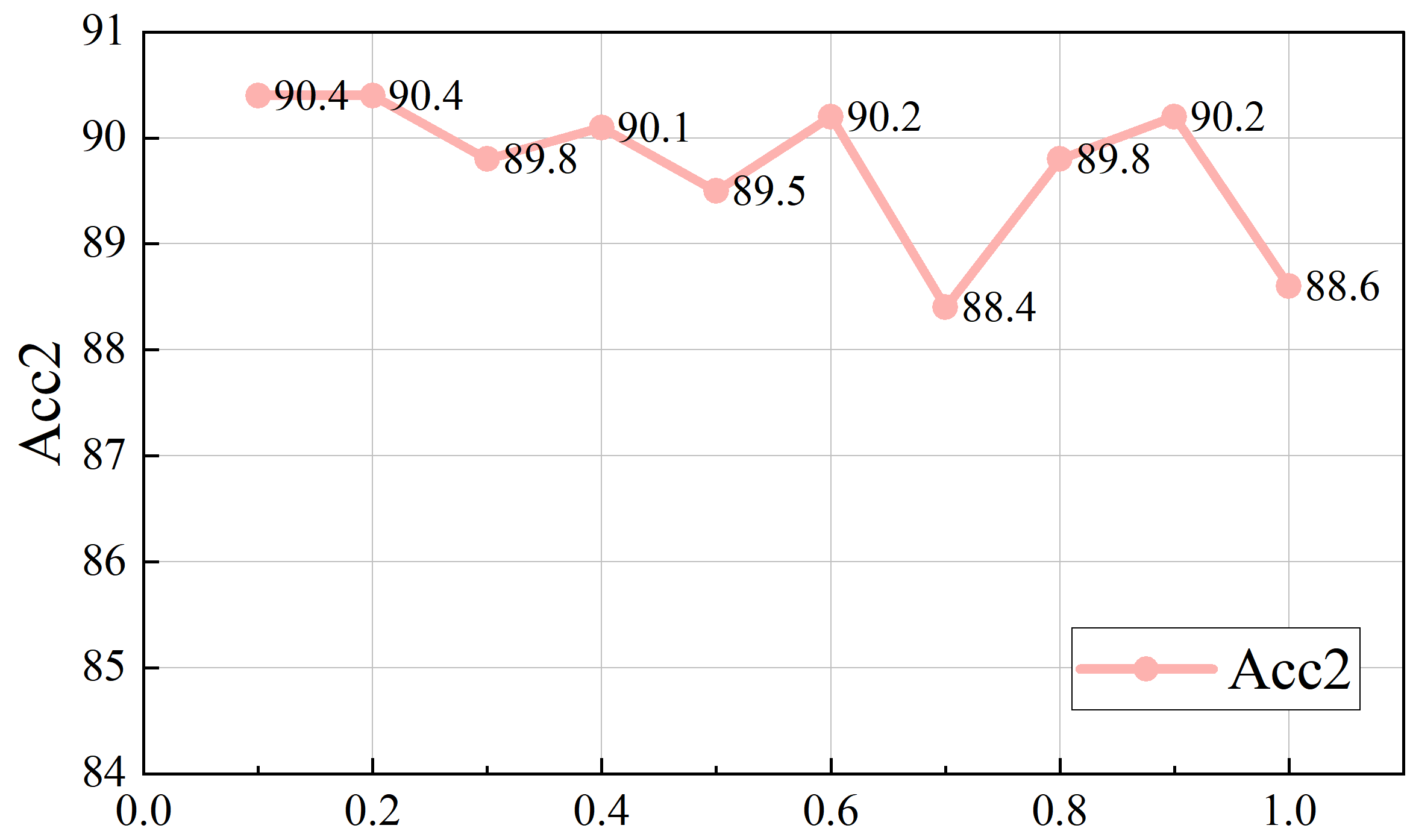}%
        \label{fig:alpha-acc2}%
    }%
    \subfigure[$\mathcal{L}_{\text{recon}}$ Weight $\alpha$ (MAE)]{%
        \centering
        \includegraphics[width=0.23\textwidth]{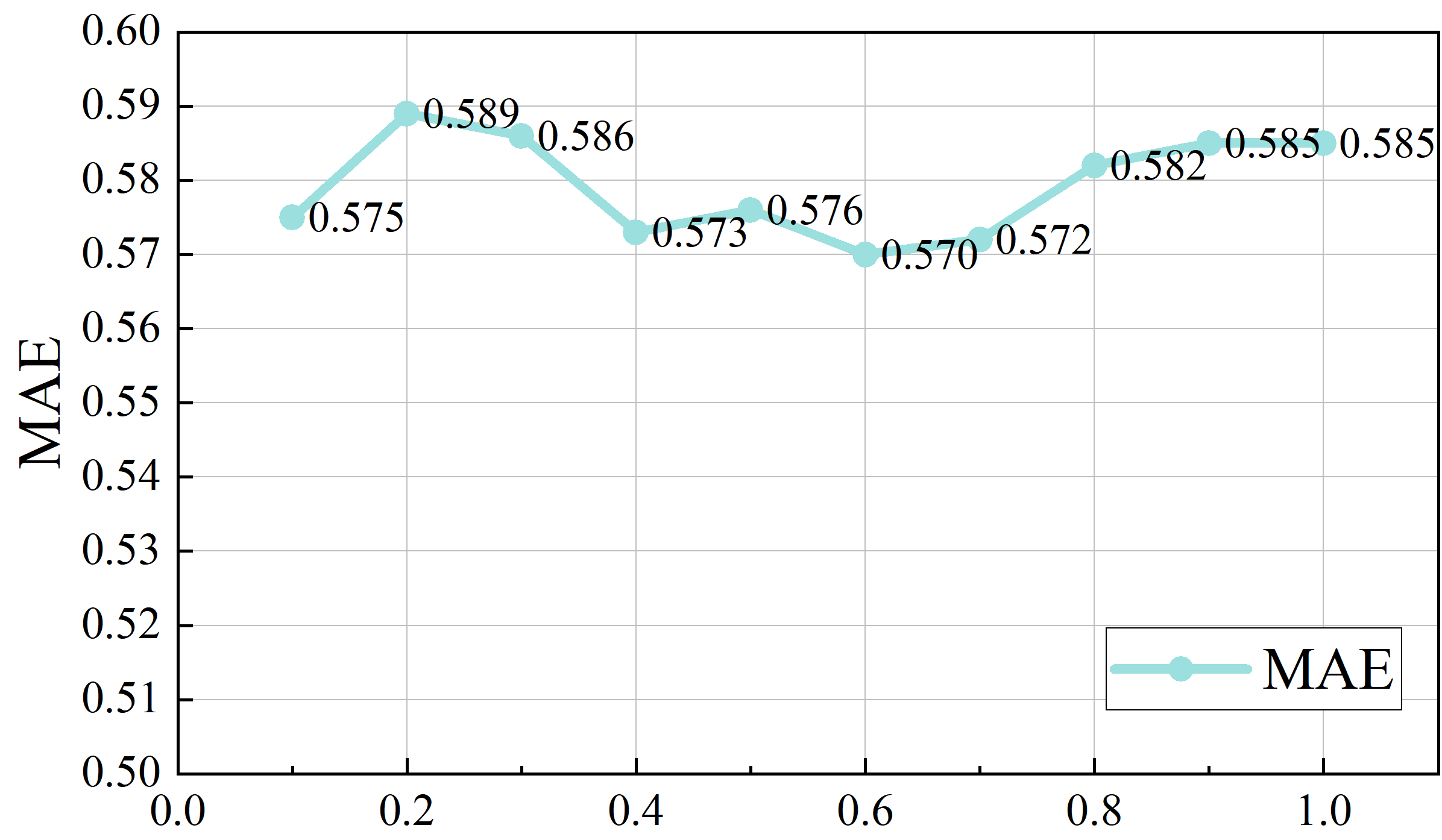}%
        \label{fig:alpha-mae}%
    }%
    \subfigure[$\mathcal{L}_{\text{IB}}$ Weight $\lambda$ (Acc2)]{%
        \centering
        \includegraphics[width=0.23\textwidth]{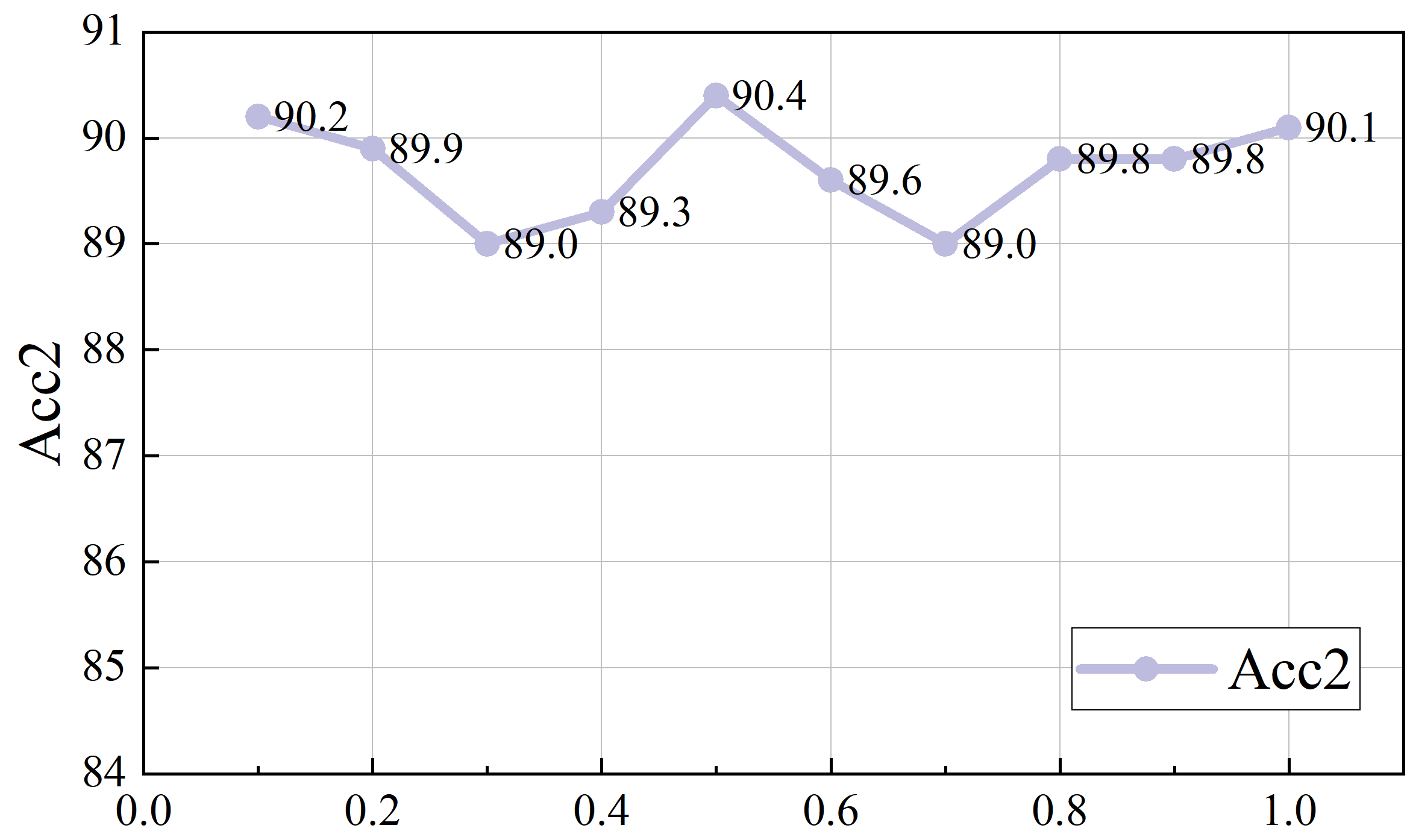}%
        \label{fig:lambda-acc2}%
    }%
    \subfigure[$\mathcal{L}_{\text{IB}}$ Weight $\lambda$ (MAE)]
    {%
        \centering
        \includegraphics[width=0.23\textwidth]{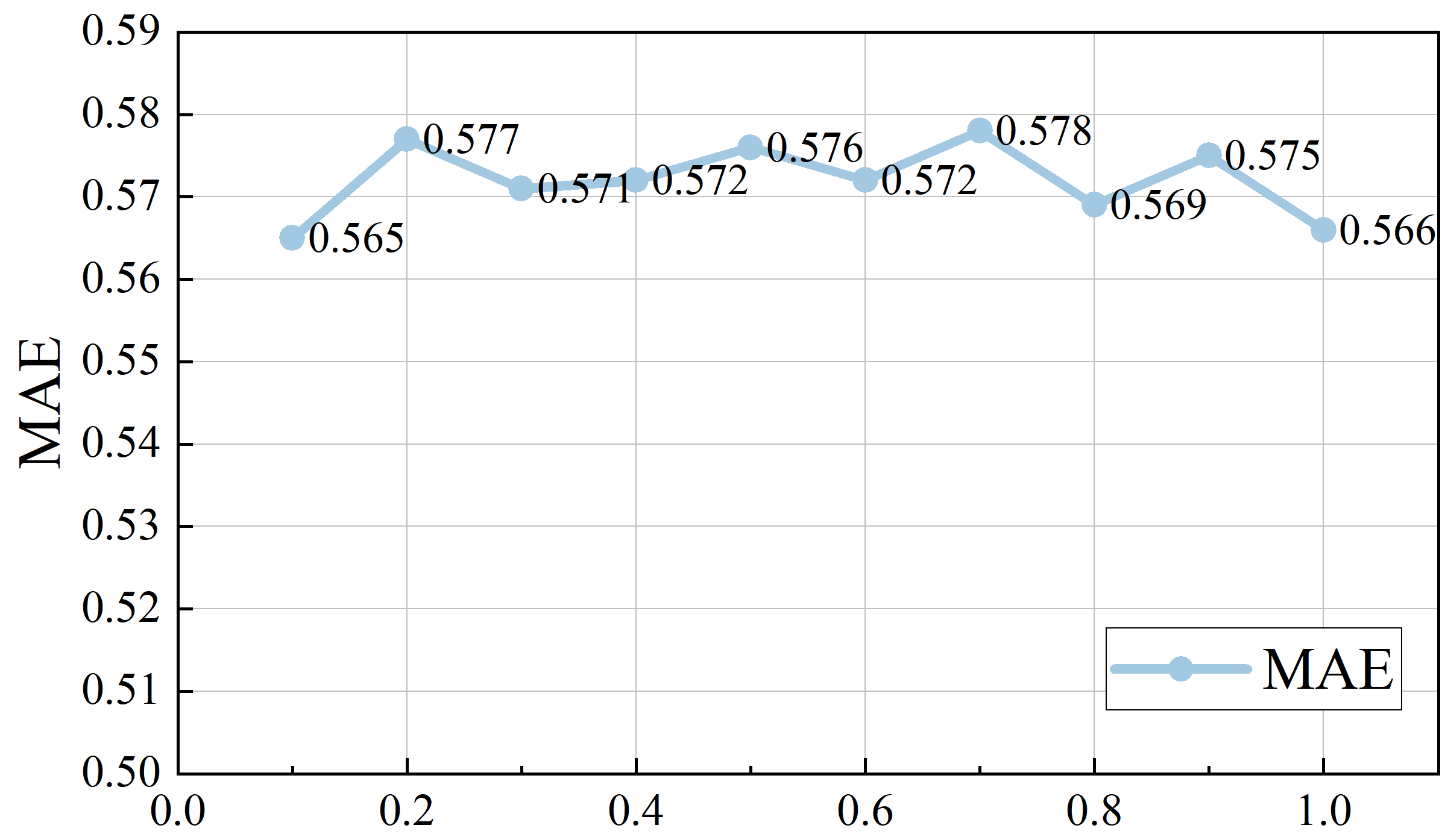}%
        \label{fig:lambda-mae}%
    }%
    \caption{Acc2 and MAE w.r.t. the impact of reconstruction loss weight $\alpha$ and inter-modal information bottleneck loss weight $\lambda$.}
    \label{fig:hyperparameter}
\end{figure*}

\paragraph{\textbf{Multimodal Fusion and Predictor.}} After reconstructing the missing modalities, we obtain a complete set
of modality representations by retaining the original representations
of the available modalities and replacing the missing ones with their
reconstructed counterparts. Specifically, for each modality
$m\in\mathcal{M}$, we define
\begin{equation}
\overline{\bm{X}}_m
=
\begin{cases}
\bm{X}_m, & m\in\mathcal{O},\\
\widehat{\bm{X}}_m, & m\in\mathcal{S}.
\end{cases}
\label{eq:completed_representation}
\end{equation}

The completed modality representations are concatenated according to
a fixed modality order and then processed by a fusion
network and predictor:
\begin{equation}
\bm{X}_{\mathrm{fuse}}
=
F_f
\left(
\operatorname{Concat}_{m\in\mathcal{M}}
\overline{\bm{X}}_m;
\theta_f
\right),
\end{equation}
\begin{equation}
\widehat{y}
=
F_p
\left(
\bm{X}_{\mathrm{fuse}};
\theta_p
\right).
\end{equation}
where $F_f$ and $F_p$ are implemented via multilayer perceptrons (MLPs), with architectural details provided in the
Appendix.

\subsection{Training Objective}
Let $\mathcal{P}
=
\left\{
(o,s)
\mid
o\in\mathcal{O},
s\in\mathcal{S}
\right\}$ denote the set of valid source--target pairs. For
$|\mathcal{S}|>0$, the information bottleneck loss is averaged over
all valid pairs:
\begin{equation}
\begin{aligned}
\mathcal{L}_{\mathrm{IB}}
&=
\mathcal{L}_{\mathrm{KL}}
+
\beta\mathcal{L}_{\mathrm{InfoNCE}}
\\
&=
\frac{1}{|\mathcal{P}|}
\sum_{(o,s)\in\mathcal{P}}
\left(
\mathcal{L}_{\mathrm{KL}}^{o\rightarrow s}
+
\beta
\mathcal{L}_{\mathrm{InfoNCE}}^{o\rightarrow s}
\right).
\end{aligned}
\label{eq:overall_ib}
\end{equation}

To directly supervise the recovery of missing modalities, we define the
reconstruction loss as
\begin{equation}
\mathcal{L}_{\mathrm{recon}}
=
\frac{1}{|\mathcal{S}|d}
\sum_{s\in\mathcal{S}}
\left\|
\widehat{\bm{X}}_s-\bm{X}_s
\right\|_2^2,
\label{eq:recon_loss}
\end{equation}
where $d$ denotes the dimensionality of the unimodal representation.
Meanwhile, the final prediction is optimized using the task-specific loss
\begin{equation}
\mathcal{L}_{\mathrm{task}}
=
\ell_{\mathrm{task}}
\left(
\widehat{y},y
\right).
\end{equation}

Specifically, we adopt the $\ell_1$ loss for MSA, cross-entropy loss for MER and HDC, and binary cross-entropy loss for MGC.
The total training loss is formulated as
\begin{equation}
\mathcal{L}_{\mathrm{total}}
=
\mathcal{L}_{\mathrm{task}}
+
\alpha\mathcal{L}_{\mathrm{recon}}
+
\lambda
\left(
\mathcal{L}_{\mathrm{KL}}
+
\beta\mathcal{L}_{\mathrm{InfoNCE}}
\right),
\label{eq:total_loss}
\end{equation}
where $\alpha$ and $\lambda$ control the contributions of the
reconstruction and inter-modal information bottleneck objectives, respectively.
Here, $\mathcal{L}_{\mathrm{KL}}$ constrains excessive
source-specific information, $\mathcal{L}_{\mathrm{InfoNCE}}$
encourages the preservation of target-associated information, and
$\mathcal{L}_{\mathrm{recon}}$ provides direct feature-level
supervision for missing-modality reconstruction.

During training, a masked target representation is used only to evaluate
$\mathcal{L}_{\mathrm{InfoNCE}}$ and
$\mathcal{L}_{\mathrm{recon}}$. During inference, ImIBR has no access
to the missing target modality. When $\mathcal{S}$ is empty,
$\mathcal{L}_{\mathrm{IB}}$ and $\mathcal{L}_{\mathrm{recon}}$ are
set to zero. Due to space limitations, the detailed training protocol and missing-modality settings are provided in the Appendix.

\section{Experiment}

To evaluate ImIBR, we employ five multimodal benchmarks: CMU-MOSI \cite{zadeh2016multimodal}, CMU-MOSEI \cite{MOSEI}, IEMOCAP \cite{Busso2008IEMOCAP}, AVMNIST \cite{lee2017making}, and MM-IMDb \cite{vielzeuf2018centralnet}. 
Due to space restrictions, we place the experimental details, baselines, datasets, and additional results to the Appendix.

\subsection{Results on MAC Tasks}

\begin{table*}[t]
\centering
\vspace{-0.em}
\resizebox{0.9\textwidth}{!}{
\begin{tabular}{@{}cccccccccc}
\noalign{\hrule height 1pt} 
\multirow{2.5}{*}{Model} & \multicolumn{7}{c}{\textbf{Modalities}} \\
\cmidrule(r){2-8}
& $\{l\}$ & $\{v\}$ & $\{a\}$ & $\{l,v\}$ & $\{l,a\}$ & $\{v,a\}$ & Avg. \\
\hline
\hline
\multicolumn{8}{c}{\textbf{Results on CMU-MOSI}} \\ 
\hline
& Acc2/F1/Acc7 & Acc2/F1/Acc7 & Acc2/F1/Acc7 & Acc2/F1/Acc7 & Acc2/F1/Acc7 & Acc2/F1/Acc7 & Acc2/F1/Acc7 \\
\hline
GCNet$^\dagger$\cite{gcnet} & 83.7/83.6/42.3 & 56.1/55.7/16.9 & 56.1/54.5/16.6 & 84.3/84.2/43.4 & 84.3/84.2/43.4 & 62.0/61.9/17.2 & 71.1/70.7/30.0 \\
IMDer$^\dagger$\cite{imder} & 84.8/84.7/44.8 & 61.3/60.8/\underline{22.2} & 62.0/62.2/\underline{22.0} & 85.5/85.4/45.3 & 85.4/85.3/45.0 & 63.6/63.4/\underline{23.8} & 73.8/73.6/33.9 \\
LNLN\cite{lnln} & 84.9/84.7/45.1 & 52.2/58.9/18.8 & 52.2/58.9/18.0 & 84.3/84.6/44.6 & 84.9/85.2/\underline{45.1} & 52.2/58.9/18.8 & 68.5/71.9/31.7 \\
EUAR\cite{euar} & 86.0/86.0/\underline{46.1} & \underline{64.9}/\underline{64.9}/\textbf{23.6} & 63.0/\underline{62.3}/\textbf{23.2} & 86.2/86.2/\underline{45.5} & 86.1/86.1/44.7 & \underline{66.1}/\underline{65.8}/\textbf{24.2} & 75.4/75.2/\underline{34.5} \\
MoMKE\cite{momke} & 86.6/86.5/----- & 63.4/63.3/----- & \underline{63.2}/58.6/----- & 87.2/87.2/----- & 87.0/87.0/----- & 64.0/64.7/----- & 75.2/74.6/----- \\
TMDC\cite{zhuang2025tmdc} & \underline{87.4}/\underline{87.3}/----- & 64.6/64.8/----- & 62.4/60.2/----- & \underline{88.0}/\underline{87.9}/----- & \underline{87.5}/\underline{87.5}/----- & 65.4/65.6/----- & \underline{75.9}/\underline{75.5}/----- \\
\hline
\textbf{ImIBR} & \textbf{90.1/90.2/52.2} & \textbf{66.6/66.8/}21.1 & \textbf{ 66.3/66.0/}21.3 & \textbf{90.1/90.0/52.2} & \textbf{90.4/90.4/52.2} & \textbf{ 67.1/67.1/}22.2 & \textbf{ 78.4/78.4/36.8} \\
\hline
\hline
\multicolumn{8}{c}{\textbf{Results on CMU-MOSEI}} \\ 
\hline
& Acc2/F1/Acc7 & Acc2/F1/Acc7 & Acc2/F1/Acc7 & Acc2/F1/Acc7 & Acc2/F1/Acc7 & Acc2/F1/Acc7 & Acc2/F1/Acc7 \\
\hline
GCNet$^\dagger$\cite{gcnet} & 83.0/83.2/51.2 & 61.9/61.6/41.7 & 60.2/60.3/41.1 & 84.3/84.4/51.1 & 84.3/84.4/51.3 & 64.1/57.2/42.0 & 73.0/71.8/46.4 \\
IMDer$^\dagger$\cite{imder} & 84.5/84.5/52.5 & 63.9/63.6/\underline{42.6} & 63.8/60.6/\underline{41.7} & 85.0/85.0/53.1 & 85.1/85.1/53.1 & 64.9/63.5/\underline{42.8} & 74.5/73.7/47.6 \\
LNLN\cite{lnln} & 84.1/84.4/50.1 & 62.9/\underline{77.2}/34.7 & 62.9/\underline{77.2}/38.4 & 84.1/84.7/50.7 & 84.1/84.4/50.2 & 62.9/\underline{77.2}/38.4 & 73.5/\underline{80.8}/43.8 \\
EUAR\cite{euar} & 85.3/85.2/\underline{52.9} & 66.3/65.3/\underline{42.4} & 64.5/60.7/41.6 & 86.0/86.0/\underline{53.2} & 85.1/85.1/\underline{53.7} & 66.3/65.3/42.7 & 75.6/74.6/\underline{47.8} \\
MoMKE\cite{momke} & 86.5/86.4/----- & 70.1/70.2/----- & 72.6/71.0/----- & 86.8/86.7/----- & 86.7/86.6/----- & 73.3/71.8/----- & 79.3/78.8/----- \\
TMDC\cite{zhuang2025tmdc} & \underline{86.9}/\underline{86.8}/----- & \underline{71.6}/70.7/----- & \underline{73.6}/72.2/----- & \underline{87.5}/\underline{87.4}/----- & \underline{87.2}/\underline{87.1}/----- & \underline{74.1}/73.4/----- & \underline{80.1}/79.6/----- \\
\hline

\textbf{ImIBR} & \textbf{87.6/87.6/55.4} &  \textbf{78.2}/\textbf{77.5}/\textbf{44.3} & \textbf{78.1}/\textbf{77.3}/\textbf{42.2} &  \textbf{87.9/87.9/56.1} & 
 \textbf{87.9/87.9/56.0} & 
\textbf{78.9}/\textbf{78.3}/\textbf{43.7} & 
\textbf{83.1/82.8/49.6} \\
\hline
\hline
\multicolumn{8}{c}{\textbf{Results on IEMOCAP}} \\ 
\hline
& WA/UA & WA/UA & WA/UA & WA/UA & WA/UA & WA/UA & WA/UA \\
\hline
MMIN\cite{mmin} & 66.6/68.0 & 52.5/51.6 & 56.6/59.0 & 72.7/73.6 & 72.9/75.1 & 64.0/65.4 & 64.2/65.5 \\
IF-MMIN\cite{if-mmin} & 67.0/68.2 & 52.0/50.4 & 55.0/53.2 & 72.7/73.6 & 74.1/75.4 & 65.3/66.5 & 64.3/64.6 \\
CIF-MMIN\cite{cif-mmin} & 68.0/69.3 & 53.3/51.3 & 56.3/58.4 & 73.2/74.0 & 74.3/75.7 & 65.7/66.9 & 65.1/65.9 \\
ADMC\cite{admc} & 71.4/74.1 & \underline{59.8}/\underline{57.2} & 59.2/61.6 & 75.2/\underline{78.5} & 74.1/76.6 & \underline{72.1}/\textbf{72.9} & 68.6/70.2 \\
MoMKE\cite{momke} & \underline{77.8}/\textbf{78.4} & 58.6/54.7 & 70.3/\underline{71.4} & 77.9/77.8 & \underline{79.9}/\underline{79.5} & 68.9/67.7 & 72.2/71.6 \\
TMDC\cite{zhuang2025tmdc} & \textbf{77.9}/\textbf{78.4} & 59.2/55.3 & \underline{70.5}/\underline{71.4} & \underline{78.2}/78.3 & \textbf{80.0}/\textbf{81.5} & 70.2/69.9 & \underline{72.7}/\underline{72.5} \\
\hline

\textbf{ImIBR} & 77.0/\underline{77.4} & \textbf{71.2/69.4} & \textbf{73.2/73.2} & \textbf{79.1/79.0} & 78.5/79.0 & \textbf{73.2}/\underline{71.8} & \textbf{75.4/75.0} \\
\noalign{\hrule height 1pt} 
\end{tabular}
}
\caption{Baseline comparison under fixed missing setting. The results marked with $^\dagger$ are taken from \cite{imder}.}
\label{tab:fix_result}
\vspace{-0.3cm}
\end{table*}

\subsubsection{Result under Complete Modality Setting.}

We evaluate ImIBR on the MSA task, with results summarized in Table~\ref{tab:msa}. In our experiments, we adopt DeBERTa \cite{deberta} as the language encoders. Overall, ImIBR achieves state-of-the-art performance across all evaluation metrics on both CMU-MOSI and CMU-MOSEI benchmarks, regardless of the encoder configuration. 
on CMU-MOSI dataset, ImIBR outperforms the best baseline Multimodal Boosting by 2\% in terms of Acc2, and reduces the MAE by over 7.7\%. on CMU-MOSEI dataset, ImIBR outperforms the best baseline PMRL by around 3\% in terms of Acc7, and reduces the MAE by over 5.5\%.
We also experiment on the IEMOCAP dataset. Due to space limitations, more detailed experimental settings and results are placed in the Appendix, which further validates the generalization capability of ImIBR.
This advantage is primarily attributed to ImIBR's dual MI constraints, which refine the information representation by encouraging cross-modal information flow while simultaneously suppressing modality-specific noise. Such synergistic optimization is particularly beneficial for sentiment analysis, where fine-grained semantic discrimination relies heavily on precise cross-modal alignment.

\subsubsection{Results under Fixed Missing Setting.}

The results that evaluate the robustness of ImIBR under missing-modality scenarios are presented in Table~\ref{tab:fix_result}.
Experimental results demonstrate that ImIBR consistently achieves stable and superior performance across all datasets and missing configurations, outperforming all compared methods in terms of average performance on all three benchmarks. Concretely, on CMU-MOSI, ImIBR surpasses TMDC by 2.5\% and 2.9\% in Acc2 and F1, respectively, and outperforms EUAR by 2.3\% in Acc7. On CMU-MOSEI, ImIBR attains average scores of 83.1\% in Acc2 and 49.6\% in Acc7, substantially exceeding other baselines. On IEMOCAP, ImIBR achieves improvements of 3.2\% and 3.4\% over MoMKE in WA and UA, respectively.
Notably, the performance of ImIBR does not exhibit significant degradation across different missing modality types, consistently maintaining a high level. This observation strongly demonstrates the strong generalization capability of our method under various missing scenarios, highlighting its superiority in handling modality-incomplete tasks. We attribute this advantage to MI-based mechanism in ImIBR, which enables the learned information feature to maximally preserve the original information of the missing modality. 
Consequently, the reconstruction module can generate features that closely approximate the original modality for effective fusion and prediction, ultimately yielding superior results over existing approaches.

\subsection{Results on MGC and HDC Tasks}

To verify the generalization capability of ImIBR beyond MAC task, we transfer it to two additional datasets, AVMNIST \cite{lee2017making} and MM-IMDb \cite{vielzeuf2018centralnet}, with results reported in Table~\ref{tab:avmnist_missing} and Table~\ref{tab:mmimdb_missing}, respectively. Experimental results demonstrate that ImIBR achieves the best performance across all datasets and under various missing configurations, while its average performance also surpasses the state-of-the-art methods, SimMLM and IM-Fuse. Concretely, on AVMNIST, ImIBR outperforms SimMLM by 2.18\% in average performance, and on MM-IMDb, it exceeds IM-Fuse by 1.86\%. These results thoroughly validate the strong generalization ability of ImIBR across different tasks scenarios. AVMNIST and MM-IMDb are multi-class and binary classification tasks, respectively. However, ImIBR is not inherently constrained by the task type. Even under such multi-class settings, ImIBR enables the information representation to capture the distinctive information of the missing modality, which directly governs the final classification predictions.

\begin{table}[H]
\centering
\begingroup
\footnotesize
\setlength{\tabcolsep}{5.2pt}
\renewcommand{\arraystretch}{1.25}

\resizebox{0.95\linewidth}{!}{%
\begin{tabular}{@{}l ccc c@{}}
\specialrule{1.1pt}{0pt}{0pt}
\multirow{2}{*}{Model} &
\multicolumn{3}{c}{Setting} &
\multicolumn{1}{c}{\multirow{2}{*}{Avg.}} \\
\cmidrule(lr){2-4}
& \IAImgOnly
& \IAAudOnly
& \IABoth
& \\
\specialrule{0.8pt}{0pt}{0pt}

U-HVED \cite{dorent2019hetero}      & 87.67 & 92.82 & 97.70 & 92.73 \\
MaM \cite{zeng2024missing}        & 89.00 & 96.74 & 99.13 & 94.96\\
IM-Fuse \cite{pipoli2025fuse}   & 90.43 & 96.40 & 99.33 & 95.39 \\
SimMLM \cite{li2025simmlm}     & 93.40 & 94.00 & 99.07 & 95.49 \\
CyIN \cite{lincyin}     & 96.00 & 88.67 & 98.67 & 94.44 \\
\hline
\textbf{ImIBR}
            & \textbf{96.67}
            & \textbf{97.00}
            & \textbf{99.33}
            & \textbf{97.67} \\
\specialrule{1.1pt}{0pt}{0pt}
\end{tabular}}
\caption{\label{tab:avmnist_missing}Accuracy ($\%$) results on AVMNIST under complete and missing modalities. $I$ and $A$ denote Image and Audio.}
\endgroup
\vspace{-0.3cm}
\end{table}

\subsection{Analysis on Hyperparameters $\alpha$ \& $\lambda$}

To investigate the influence of the loss weights $\alpha$ and $\lambda$ in ImIBR, we conduct a sensitivity analysis on the CMU-MOSI dataset by varying the reconstruction loss weight $\alpha$ and the inter-modal information bottleneck loss weight $\lambda$.

\subsubsection{Effect of Reconstruction Loss Weight $\alpha$.} 

The reconstruction loss weight $\alpha$ controls the contribution of missing-modality reconstruction. As shown in Fig~\ref{fig:alpha-acc2} and Fig~\ref{fig:alpha-mae}, increasing $\alpha$ initially improves performance, while excessively increasing it leads to degradation. 
A moderate reconstruction weight encourages the model to exploit complementary information from available modalities and learn accurate missing-modality representations.
However, when $\alpha$ becomes excessively large, the performance gradually decreases (e.g., Acc2 drops to 88.6 at $\alpha=1.0$),
because an excessively large $\alpha$ may bias the model toward reconstructing redundant modality details, conflicting with the objective of ImIBR for learning minimal sufficient representations.
Therefore, excessive reliance on reconstruction can introduce redundant or task-irrelevant information, ultimately harming downstream sentiment prediction.

\begin{table}[H]
\centering
\begingroup
\footnotesize
\setlength{\tabcolsep}{5.2pt}
\renewcommand{\arraystretch}{1.25}

\resizebox{0.95\linewidth}{!}{%
\begin{tabular}{@{}l ccc c@{}}
\specialrule{1.1pt}{0pt}{0pt}
\multirow{2}{*}{Model} &
\multicolumn{3}{c}{Setting} &
\multicolumn{1}{c}{\multirow{2}{*}{Avg.}} \\
\cmidrule(lr){2-4}
& \TITextOnly
& \TIImgOnly
& \TIBoth
& \\
\specialrule{0.8pt}{0pt}{0pt}

U-HVED \cite{dorent2019hetero}     & 44.26 & 39.63 & 44.04 & 42.64 \\
MaM \cite{zeng2024missing}        & 54.60 & 45.00 & 56.44 & 52.01 \\
IM-Fuse \cite{pipoli2025fuse}    & 57.90 & 44.63 & 59.93 & 54.15\\
SimMLM \cite{li2025simmlm}     & 58.74 & 42.30 & 60.35 & 53.80 \\
CyIN \cite{lincyin}          & 58.98 & 43.99 & 61.29 & 54.75 \\
\hline
\textbf{ImIBR}
            & \textbf{59.99}
            & \textbf{46.02}
            & \textbf{62.02}
            & \textbf{56.01} \\
\specialrule{1.1pt}{0pt}{0pt}
\end{tabular}
}
\caption{\label{tab:mmimdb_missing}F1-Micro ($\%$) results on MM-IMDb under complete and missing modalities. $T$ and $I$ denote Text and Image.}
\endgroup
\vspace{-0.3cm}
\end{table}


\subsubsection{Effect of Inter-modal Information Bottleneck Loss Weight $\lambda$.}

The parameter $\lambda$ controls the strength of the inter-modal information bottleneck constraint.
Fig~\ref{fig:lambda-acc2} and Fig~\ref{fig:lambda-mae} illustrate the impact of different $\lambda$ values.
The results show that ImIBR maintains stable performance across different $\lambda$ settings. 
By increasing $\lambda$ from small values, the model receives stronger regularization to filter out redundant and modality-specific noise from available modalities. 
Consequently, the learned information representation become more compact and better aligned with the semantic information required for reconstructing the missing modality.
However, increasing $\lambda$ beyond a certain point yields diminishing returns, as available modalities cannot fully encode the semantic information of the missing modality. Once irrelevant information is sufficiently filtered, further increasing $\lambda$ cannot provide additional useful information, leading to limited performance gains.
Overall, a properly weighted information bottleneck objective enables ImIBR to retain sufficient target-related information while suppressing redundant cross-modal interference, which is consistent with the theoretical motivation of the inter-modal information bottleneck.

\subsection{Visualization of Modality Reconstruction}

\begin{figure}[t]
\centering
\includegraphics[width=0.35\textwidth]{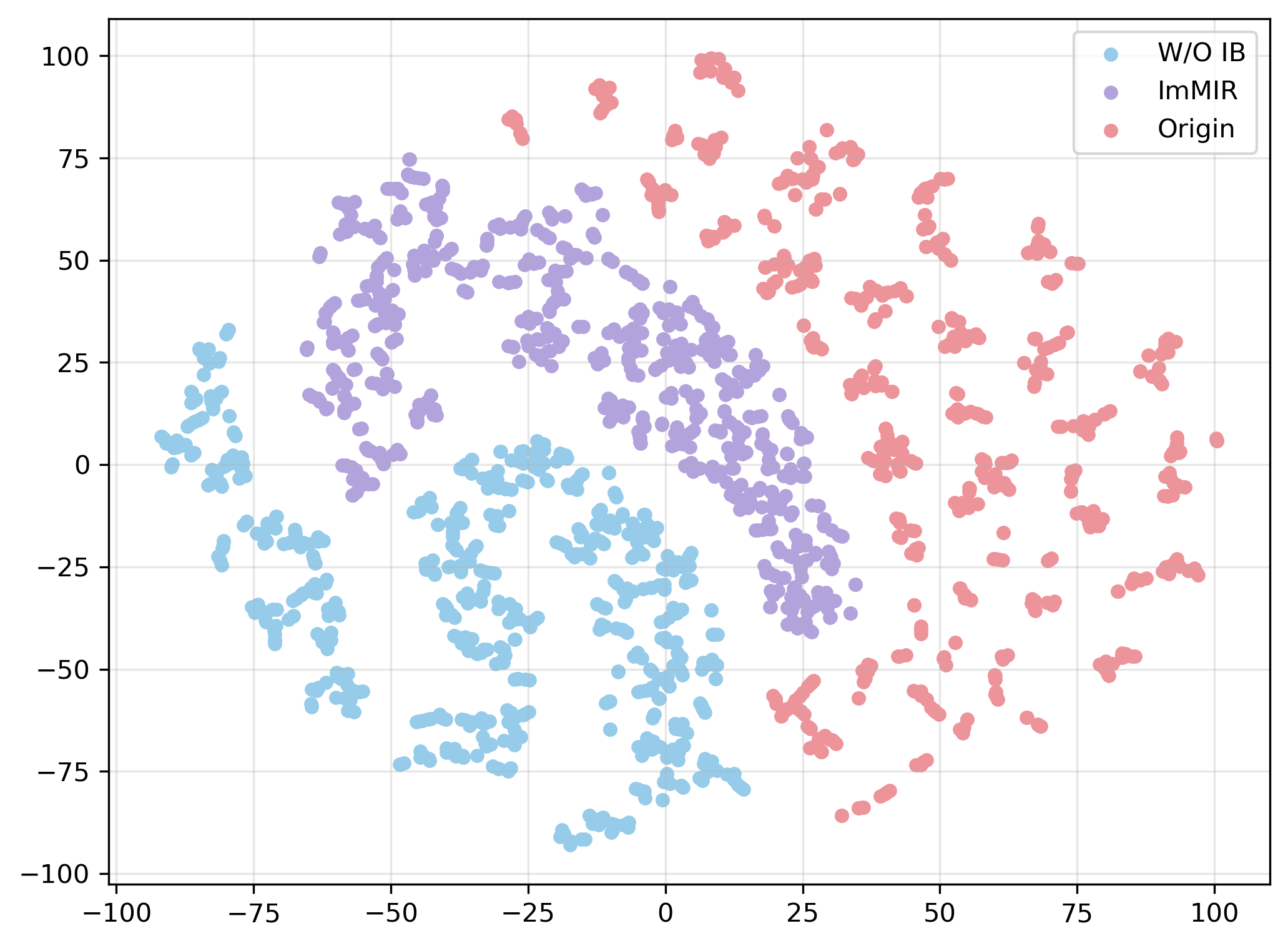}
\caption{Visualization of the original representations and the reconstructed reconstructions. ImIBR and W/O IB indicate the reconstructed features produced with and without the inter-modal information bottleneck constraint, respectively.}
\label{fig:tsne}
\vspace{-0.2cm}
\end{figure}

To verify the significance of the inter-modal information bottleneck for modality reconstruction, we visualize the original and reconstructed representations using t-SNE \cite{van2008visualizing} on the CMU-MOSI test set. We set vision as the missing modality and use language and acoustic to generate the corresponding information representations for modality reconstruction.
As shown in Fig.~\ref{fig:tsne}, the features recovered by ImIBR are significantly closer to the original features. This stems from the inter-modal information bottleneck explicitly maximizes the MI between the information features and the original modality features while simultaneously suppressing redundant information, thereby enabling the information features to preserve essential modality-specific information and yield reconstructions that closely resemble the originals. In contrast, traditional features reconstruction strategy exhibits a much larger deviation from original representations, indicating inferior reconstruction fidelity. This comparison demonstrates the indispensable role of the inter-modal information bottleneck in modality reconstruction.

\subsection{Ablation Studies}

The ablation results are shown in Table~\ref{ablation}:


\subsubsection{The effect of MI Maximization Loss (W/O $\mathcal{L}_{\text{InfoNCE}}$).}

Removing $\mathcal{L}_{\text{InfoNCE}}$ leads to a drop of 0.8\% in Acc7 and 1.6\% in Acc2 on CMU-MOSI, while the CMU-MOSEI dataset shares the similar trend. This decline is attributed to learn effective representations of missing modalities and improving reconstruction quality, which prevents the information feature $Z$ from adequately capturing the original information of the missing modality, resulting in deviations between the reconstructed features and the ground-truth modality, and consequently undermining the final predictions. 

\subsubsection{The effect of MI Minimization Loss (W/O $\mathcal{L}_{\text{KL}}$).}

Removing $\mathcal{L}_{\text{KL}}$ leads to Acc7 drops of 0.7\% and 1.0\% on CMU-MOSI and CMU-MOSEI, respectively. This degradation occurs because $\mathcal{L}_{\text{KL}}$ serves as a critical regularizer that prevents the information representation $Z$ learning redundant information from other available modalities. Without this constraint, $Z$ inevitably absorbs irrelevant cross-modal information, which degrades prediction accuracy when passed to the fusion network.
These results underscore the indispensable role of the MI minimization constraint in filtering out cross-modal redundancy and shielding the model from irrelevant interference, without which $Z$ would absorb task-irrelevant information that fails to contribute to predictions and introduces detrimental noise.

To clearly highlight the importance of IB in our model, we remove $\mathcal{L}_{\text{IB}}$ entirely, resulting in ACC7 drops of 4.6\% and 1.3\% on CMU-MOSI and CMU-MOSEI, respectively. This is because $Z$ retain redundant information, causing the reconstructed features to contain information extraneous to the target modality and thereby directly degrading performance.

\begin{table}
\vspace{-0.cm}
\centering
\vspace{-0.cm}
\resizebox{\linewidth}{!}{
\setlength\tabcolsep{5pt}
\renewcommand\arraystretch{1.2}
\begin{tabular}{c||c|c|c|c|c|c}
\noalign{\hrule height 1pt} 
& \multicolumn{3}{c|}{CMU-MOSI} & \multicolumn{3}{c}{CMU-MOSEI} \\ 
\cline{2-7}
\multirow{-2}{*}{\textbf{Model}}
& \textbf{Acc7}$\uparrow$  & \textbf{Acc2}$\uparrow$  & \textbf{MAE}$\downarrow$ & \textbf{Acc7}$\uparrow$  & \textbf{Acc2}$\uparrow$  & \textbf{MAE}$\downarrow$  \\ 
\hline \hline
   W/O $\mathcal{L}_{\text{InfoNCE}}$ & 49.6 & \underline{88.9} & 0.624 & 54.7 & \textbf{88.1} &  \underline{0.487} \\
    W/O $\mathcal{L}_{\text{KL}}$ & \underline{49.7} & 88.4 & \textbf{0.581} & \underline{55.0} & \underline{88.0} &  0.489 \\
     W/O $\mathcal{L}_{\text{IB}}$ & 46.1 & \underline{88.9} & 0.656 & 54.7 & 87.9 & 0.518 \\
      W/O $\mathcal{L}_{\text{recon}}$ & 48.4 & 88.6 & 0.614 & 54.5 & 87.8 & 0.494 \\
  \hline
ImIBR & \textbf{50.7} & \textbf{90.5}  & \underline{0.585}   & \textbf{56.0}  &  \underline{88.0} & \textbf{0.481} \\  

\noalign{\hrule height 1pt} 
\end{tabular}
}
\caption{\label{ablation}Ablation studies on two datasets.}
\vspace{-0.3cm}
\end{table}

\subsubsection{The effect of Reconstruction Loss (W/O $\mathcal{L}_{\text{recon}}$).}

Removing $\mathcal{L}_{\text{recon}}$ leads to relatively significant performance drops across all metrics on both CMU-MOSI and CMU-MOSEI, with Acc7 decreasing by 2.3\% and 1.5\% on the two datasets, respectively. 
The underlying reason is that the MI-related losses only affect the learning quality of the information feature $Z$ without directly constraining the final reconstruction output. By contrast, the reconstruction loss is the sole term that directly supervises the discrepancy between the reconstructed features and the ground-truth missing modality. Once $\mathcal{L}_{\text{recon}}$ is removed, the model lacks effective guidance for the reconstruction process, allowing the reconstruction module to generate features that may deviate substantially from the original missing modality. These distorted features
introduce erroneous or irrelevant information that severely disrupts final predictions. This confirms that the reconstruction loss serves as a critical supervisory signal for ensuring the fidelity of reconstructed features, directly impacting the overall model performance.

\section{Conclusion}

We propose ImIBR, an innovative framework for robust multimodal learning with incomplete modalities. The core idea is to learn information vectors from each available modality for the target missing modality, regularized by a dual MI constraint that maximizes modality-specific feature to the ground-truth missing modality while minimizing contamination from task-irrelevant information in other modalities, and recovery missing modality via QT. Extensive experiments demonstrate the effectiveness of ImIBR to handle complete and incomplete modality inputs.

\section*{Acknowledgments}
This research was supported by the National Natural Science Foundation of China (92374114, 82273402), the Natural Science Foundation of Guangdong Province (2024A1515012888), the Guangdong Philosophy and Social Sciences Planning Project (No. GD26YJY34).


\bibliography{sentiment}

\section{A Unimodal Network}

This section describes the architecture of the unimodal encoders and the procedure for obtaining modality-specific representations before fusion. 
Following recent state-of-the-art methods \cite{ithp,HKT,wang2025dlf}, we leverage pre-trained language models (PLMs) \cite{hedeberta,lan2019albert} to generate informative textual representations. 
The language encoding process, which remains identical across all downstream tasks, is formulated as follows:
\begin{equation}
\label{eq6}
\begin{split}
   \bm{\hat{U}}_{l}&=\text{PLM}(\bm{U}_l;\ \theta_{l}) \in \mathbb{R}^{T_l \times d_l }\\
     \bm{X}_{l}  &=  ( \bm{\hat{U}}_{l} \bm{W}_{pro} + \bm{b}_{pro} ) \in \mathbb{R}^{T_l \times d }\\
\end{split}
\end{equation}
where $\bm{U}_l$ denotes the input token sequence and $T_l$ indicates the corresponding sequence length. 
The parameters $\bm{W}_{pro} \in \mathbb{R}^{d_l\times d}$ and $\bm{b}_{pro}\in \mathbb{R}^{1\times d}$ are learnable projection parameters that transform the output dimension of the language encoder into the shared representation space with dimension $d$.

For the MSA task, the acoustic and visual encoders are constructed based on transformer architectures \cite{transformer}. Their encoding procedures are defined as follows ($m\in \{a,v\}$):
\begin{equation}
\label{eq7}
\begin{split}
&\bm{\hat{U}}_{m}=\operatorname{Conv} 1 \mathrm{D} ( \bm{U}_{m};\ K_m ) \in \mathbb{R}^{T_m\times d}\\
  & \bm{X}_{m} = \text{Transformer}(\bm{\hat{U}}_{m};\ \theta_m) \in \mathbb{R}^{ T_m\times d}
\end{split}
\end{equation} 
where $\operatorname{Conv} 1 \mathrm{D}$ denotes the temporal convolution operation, with the convolution kernel size $K_m$ fixed to 3.

For all tasks, given the obtained unimodal feature sequence $\bm{X}_{m} \in \mathbb{R}^{ T_m \times d}$, we first perform layer normalization to alleviate distribution variations among features. 
Then, mean pooling is applied over the temporal dimension to obtain a compact modality representation, which is subsequently fed into the quality scorer:
\begin{equation}
\label{eq99}
\begin{split}
 \bm{x}_m = MeanPooling(LN(\bm{X}_m)) \in \mathbb{R}^{ 1 \times d}
\end{split}
\end{equation}

For the MER task, since the extracted acoustic and visual features are represented as non-sequential vectors \cite{gcnet}, we directly utilize multilayer perceptrons (MLPs) to project them into the shared $d$-dimensional feature space. 
The resulting representation $\bm{x}_m$ is then utilized for modality quality estimation.

For the HDC task, the modality set is defined as $\mathcal{M}=\{I,A\}$, where $I$ and $A$ represent the image and audio modalities, respectively. 
The image and audio branches are encoded by two independent modality-specific 2D encoders. 
Each encoder contains a stem module, two convolutional downsampling blocks, and an adaptive pooling layer, which gradually transform the input into a bottleneck feature map with a spatial resolution of $4 \times 4$. 
Subsequently, a modality-specific latent-distribution head is employed to estimate the bottleneck mean and log-variance, represented as $(\mu_i^{(m)}, \ell_i^{(m)})$. 
The latent representation width is set to $64$.

For the MGC task, the modality set is defined as $\mathcal{M}=\{T,I\}$, where $T$ and $I$ correspond to text and image modalities, respectively. 
For each modality $m\in\mathcal{M}$, a dedicated vector encoder maps the input feature into a latent representation space, followed by a latent-distribution head that predicts the bottleneck mean and log-variance $(\mu_i^{(m)}, \ell_i^{(m)})$. 
In our implementation, each modality encoder is composed of a two-layer MLP equipped with LayerNorm, GELU activation, and dropout. 
The latent feature dimension is set to $256$.

\section{B Theoretical Analysis}

\subsection{B.1 Derivation of MI Minimization}

We first derive the upper bound of the source information term
$I(\bm{X}_o;\bm{Z}_{o\rightarrow s})$.
The mutual information can be formulated as
\begin{equation}
I(\bm{X}_o;\bm{Z}_{o\rightarrow s})
=
\mathbb{E}_{p(\bm{x}_o)}
\Big[
D_{\mathrm{KL}}
(
q_{\psi_{o\rightarrow s}}(\bm{Z}|\bm{x}_o)
\|
q_{\psi_{o\rightarrow s}}(\bm{Z})
)
\Big],
\end{equation}
where $q_{\psi_{o\rightarrow s}}(\bm{Z})$ denotes the marginal
distribution of $\bm{Z}_{o\rightarrow s}$ induced by the encoder.
Since the marginal distribution is generally intractable, we introduce
a variational prior $r(\bm{Z})$ and decompose the mutual information as
\begin{equation}
\begin{aligned}
I(\bm{X}_o;\bm{Z}_{o\rightarrow s})
=&
\mathbb{E}_{p(\bm{x}_o)}
\mathbb{E}_{q(\bm{z}|\bm{x}_o)}
\left[
\log
\frac{
q_{\psi_{o\rightarrow s}}(\bm{z}|\bm{x}_o)
}{
q_{\psi_{o\rightarrow s}}(\bm{z})
}
\right]
\\
=&
\mathbb{E}_{p(\bm{x}_o)}
\mathbb{E}_{q(\bm{z}|\bm{x}_o)}
\left[
\log
\frac{
q_{\psi_{o\rightarrow s}}(\bm{z}|\bm{x}_o)
}{
r(\bm{z})
}
\right]
\\
&-
D_{\mathrm{KL}}
(
q_{\psi_{o\rightarrow s}}(\bm{Z})
\|
r(\bm{Z})
).
\end{aligned}
\end{equation}
Since the KL divergence is non-negative,
\begin{equation}
D_{\mathrm{KL}}
(
q_{\psi_{o\rightarrow s}}(\bm{Z})
\|
r(\bm{Z})
)
\geq 0,
\end{equation}
we obtain
\begin{equation}
\begin{aligned}
I(\bm{X}_o;\bm{Z}_{o\rightarrow s})
\leq
&
\mathbb{E}_{p(\bm{x}_o)}
\mathbb{E}_{q(\bm{z}|\bm{x}_o)}
\left[
\log
\frac{
q_{\psi_{o\rightarrow s}}(\bm{z}|\bm{x}_o)
}{
r(\bm{z})
}
\right]
\\
=&
\mathbb{E}_{p(\bm{x}_o)}
\Big[
D_{\mathrm{KL}}
(
q_{\psi_{o\rightarrow s}}
(\bm{Z}|\bm{X}_o)
\|
r(\bm{Z})
)
\Big].
\end{aligned}
\end{equation}
Therefore, the source information term is bounded by
\begin{equation}
I(\bm{X}_o;\bm{Z}_{o\rightarrow s})
\leq
\mathcal{L}_{\mathrm{KL}}^{o\rightarrow s},
\end{equation}
where the variational prior $r(\bm{Z})$ is set to the standard Gaussian
distribution $\mathcal{N}(0,I)$ in our implementation.

\subsection{B.2 Derivation of MI Maximization}

Next, we derive the lower bound of the target-related information term
$I(\bm{Z}_{o\rightarrow s};\bm{X}_s)$.
The mutual information is defined as
\begin{equation}
\begin{aligned}
I(\bm{Z}_{o\rightarrow s};\bm{X}_s)
=
D_{\mathrm{KL}}
(
p(\bm{z},\bm{x}_s)
\|
p(\bm{z})p(\bm{x}_s)
).
\end{aligned}
\end{equation}
Equivalently,
\begin{equation}
\begin{aligned}
I(\bm{Z}_{o\rightarrow s};\bm{X}_s)
=
\mathbb{E}_{p(\bm{z},\bm{x}_s)}
\left[
\log
\frac{
p(\bm{x}_s|\bm{z})
}{
p(\bm{x}_s)
}
\right].
\end{aligned}
\end{equation}
Following the contrastive learning formulation, we construct a mini-batch
with $B$ samples. For each information vector
$\bm{Z}_{o\rightarrow s}^{(i)}$, the matched target representation
$\bm{X}_s^{(i)}$ is regarded as the positive sample, while the remaining
representations $\{\bm{X}_s^{(j)}\}_{j\neq i}$ are used as negative samples.
The probability of selecting the positive pair is formulated as
\begin{equation}
p(i|\bm{z})
=
\frac{
\exp
(
\operatorname{sim}(\bm{z},\bm{x}^{(i)})/\tau
)
}{
\sum_{j=1}^{B}
\exp
(
\operatorname{sim}(\bm{z},\bm{x}^{(j)})/\tau
)
}.
\end{equation}
Accordingly, the InfoNCE objective is defined as
\begin{equation}
\mathcal{L}_{\mathrm{InfoNCE}}
=
-\frac{1}{B}
\sum_{i=1}^{B}
\log p(i|\bm{z}^{(i)}).
\end{equation}
According to the InfoNCE bound, the above contrastive objective satisfies
\begin{equation}
\mathcal{L}_{\mathrm{InfoNCE}}
\geq
\log B
-
I(\bm{Z}_{o\rightarrow s};\bm{X}_s).
\end{equation}
Rearranging the inequality gives
\begin{equation}
I(\bm{Z}_{o\rightarrow s};\bm{X}_s)
\geq
\log B
-
\mathcal{L}_{\mathrm{InfoNCE}}^{o\rightarrow s}.
\end{equation}
Therefore, minimizing the InfoNCE loss maximizes the mutual information
between the extracted information vector and the target modality
representation, which encourages $\bm{Z}_{o\rightarrow s}$ to preserve
target-relevant semantic information.

\section{C Datasets}

(1) \textbf{CMU-MOSI} \cite{zadeh2016multimodal}: 
CMU-MOSI is a widely adopted benchmark for multimodal sentiment analysis (MSA), consisting of more than 2,000 video segments collected from online platforms. 
Each video segment is manually assigned a sentiment intensity score in the range of $[-3, +3]$, where $+3$ and $-3$ correspond to the strongest positive and negative sentiments, respectively.

(2) \textbf{CMU-MOSEI} \cite{MOSEI}: 
CMU-MOSEI is a large-scale MSA dataset containing over 22,000 video clips collected from more than 1,000 YouTube speakers across 250 topics. 
The videos are sampled from diverse subjects and scenarios, covering a broad spectrum of online content. 
Each clip is annotated with both categorical emotion labels and sentiment intensity scores. Specifically, the dataset provides six emotion categories and sentiment annotations ranging from $-3$ to $+3$. 
To assess the effectiveness of MNME on the MSA task, we utilize the sentiment annotations from CMU-MOSEI, which follow the same sentiment rating protocol as CMU-MOSI.

(3) \textbf{IEMOCAP} \cite{Busso2008IEMOCAP}: 
IEMOCAP is a widely recognized benchmark for multimodal emotion recognition, incorporating textual, visual, and acoustic information. 
It contains approximately 12 hours of audiovisual recordings performed by ten professional actors, organized into five male--female pairs. 
The actors participate in both scripted and spontaneous conversations designed to elicit various emotional states. 
The dataset consists of 151 interactive dialogue sessions, which are segmented into 7,433 utterances, with each utterance evaluated by multiple annotators. 
Following previous works \cite{gcnet, mmin, if-mmin}, we formulate IEMOCAP as a four-class emotion classification problem involving happy, sad, neutral, and angry categories.

(4) \textbf{AVMNIST} (Audiovision MNIST) \cite{lee2017making}: 
AVMNIST is a bimodal digit recognition benchmark that combines handwritten digit images from MNIST \cite{lecun1998gradient} with spoken digit recordings from the Free Spoken Digit Dataset (FSDD) \cite{jackson2018jakobovski}. 
Following recent research on missing-modality learning \cite{ma2021smil}, the visual modality is represented by $28 \times 28$ grayscale images, while the acoustic modality is encoded as $20 \times 20$ MFCC spectrogram representations.

(5) \textbf{MM-IMDb} \cite{vielzeuf2018centralnet}: 
MM-IMDb is a multimodal movie genre prediction dataset consisting of 25,959 poster--plot pairs associated with 23 genre labels. 
We follow the original benchmark protocol \cite{vielzeuf2018centralnet} and use the standard training, validation, and testing split containing 15,552, 2,608, and 7,799 samples, respectively. 
Compared with AVMNIST, MM-IMDb presents greater challenges in our setting due to its multi-label classification formulation and relatively weak correspondence between visual and textual modalities.

\begin{table}
\centering
 \vspace{-0.cm}
\resizebox{0.8\columnwidth}{!}{\begin{tabular}{c|c|c|c}
 \noalign{\hrule height 1pt} 
    Dataset & Language & Acoustic & Visual  \\
 \hline
  \hline
   CMU-MOSI & 768 & 74 &  47   \\
   CMU-MOSEI & 768  & 74 & 35  \\
   IEMOCAP & 1024 & 512 & 1024 \\
  \noalign{\hrule height 1pt} 
 \end{tabular}}
\caption{ \label{tfeat}The feature dimensionality of various datasets.
 }
\end{table}%

\section{D Evaluation Metrics}

For the CMU-MOSI and CMU-MOSEI datasets, we evaluate MNME and the compared baselines using five commonly adopted metrics:

(1) \textbf{Acc7}: This metric measures the model's ability to perform seven-class sentiment classification. Specifically, both the predicted values and ground-truth sentiment scores are rounded to the nearest integer within the range of $[-3,3]$ before calculating the accuracy;

(2) \textbf{Acc2}: This metric evaluates binary sentiment discrimination performance by measuring whether the model can correctly identify positive and negative sentiments;

(3) \textbf{F1 score}: This metric considers both precision and recall and is used to evaluate binary sentiment classification performance. For the computation of Acc2 and F1 score, neutral samples are excluded;

(4) \textbf{MAE}: This metric calculates the average absolute difference between the predicted sentiment values and the corresponding ground-truth labels;

(5) \textbf{Corr}: This metric measures the correlation between predictions and labels, reflecting the degree to which the model predictions are consistent with the actual sentiment annotations.

For the IEMOCAP dataset, which is adopted for the MER task, we follow the standard four-category emotion recognition setting, including angry, happy, sad, and neutral emotions. 
The model performance is evaluated using the following metrics:

(1) \textbf{WA (Weighted Accuracy)}: The classification accuracy calculated over all utterances while considering the original class distribution;

(2) \textbf{UA (Unweighted Accuracy)}: The average classification accuracy across all emotion categories, where each class contributes equally regardless of its number of samples.

For AVMNIST dataset, we evaluate the model using classification accuracy under different modality availability configurations and additionally report the average accuracy across all settings.

For MM-IMDb dataset, we adopt F1-Micro as the evaluation metric. 
Specifically, the numbers of true positives, false positives, and false negatives are first aggregated across all samples and labels. Then, micro-precision, micro-recall, and F1-Micro are calculated based on these accumulated statistics. 
The results are presented separately for different modality availability scenarios, along with their corresponding average performance.

\section{E Feature Extraction}

We adopt the following feature extraction procedures to generate modality-specific representations.

\textbf{For MAC tasks}, the feature extraction process is described as follows:

(1) \textbf{Visual Modality}: 
Following previous works \cite{hycon,ithp}, we utilize Facet\footnote{iMotions 2017. https://imotions.com/} to obtain rich facial representations for the MSA task, including facial action units and facial landmark information.
For IEMOCAP, we follow the preprocessing pipeline adopted in existing approaches \cite{gcnet}. Specifically, face alignment is first performed using MTCNN~\cite{mtcnn}, after which a pre-trained MA-Net~\cite{ma-net} is applied to aggregate frame-level visual features into 1024-dimensional utterance-level embeddings.

(2) \textbf{Acoustic Modality}: 
For IEMOCAP, we follow the settings of previous baseline methods \cite{gcnet} and utilize the pre-trained wav2vec-large model \cite{wav2vec} to extract 512-dimensional acoustic representations.
For the other datasets, acoustic sequences are extracted using CMU-MOSI and CMU-MOSEI feature settings, including 12 Mel-frequency cepstral coefficients (MFCCs), pitch-related descriptors, speech polarity information, and other acoustic characteristics.

(3) \textbf{Language Modality}: 
For CMU-MOSI and CMU-MOSEI, following recent state-of-the-art approaches \cite{ithp,EMOE2025}, we employ DeBERTa \cite{deberta} and BERT \cite{bert} to encode textual information into semantic representations.
For IEMOCAP, we use DeBERTa-large \cite{deberta} to obtain language embeddings, maintaining consistency with existing baseline settings \cite{gcnet}.
The dimensions of the extracted modality features are summarized in Table~\ref{tfeat}.

\textbf{For HDC tasks}, each instance contains a paired grayscale digit image and an audio recording.
The visual input is resized to $28\times 28$ when necessary and normalized according to the standard MNIST statistics.
The audio modality is transformed into a $20\times 20$ MFCC representation using an $8$ kHz sampling rate, with $20$ MFCC coefficients, FFT size of $256$, hop length of $80$, window length of $256$, and $40$ Mel filters.
To ensure consistent image-audio correspondence across different experiments, the pairing relationship is fixed before training.
The original training set is further divided into training and validation subsets using a stratified $9{:}1$ split, while the test set remains unchanged.
Complete multimodal pairs are preserved at the dataset level, and missing-modality scenarios are simulated only by controlling the availability vector $a_i$.

\textbf{For MGC tasks}, each movie is represented by paired textual and poster-image feature vectors obtained from the processed benchmark release, instead of raw textual descriptions or image inputs.
Both modalities are normalized using the statistics calculated from the training data.
The complete modality pairs are maintained during dataset construction, while missing-modality settings are introduced only through the availability vector $a_i$ during training and evaluation.
We follow the predefined train/dev/test split provided by the processed benchmark representation.

\begin{figure}[t]
\centering
\includegraphics[width=0.35\textwidth]{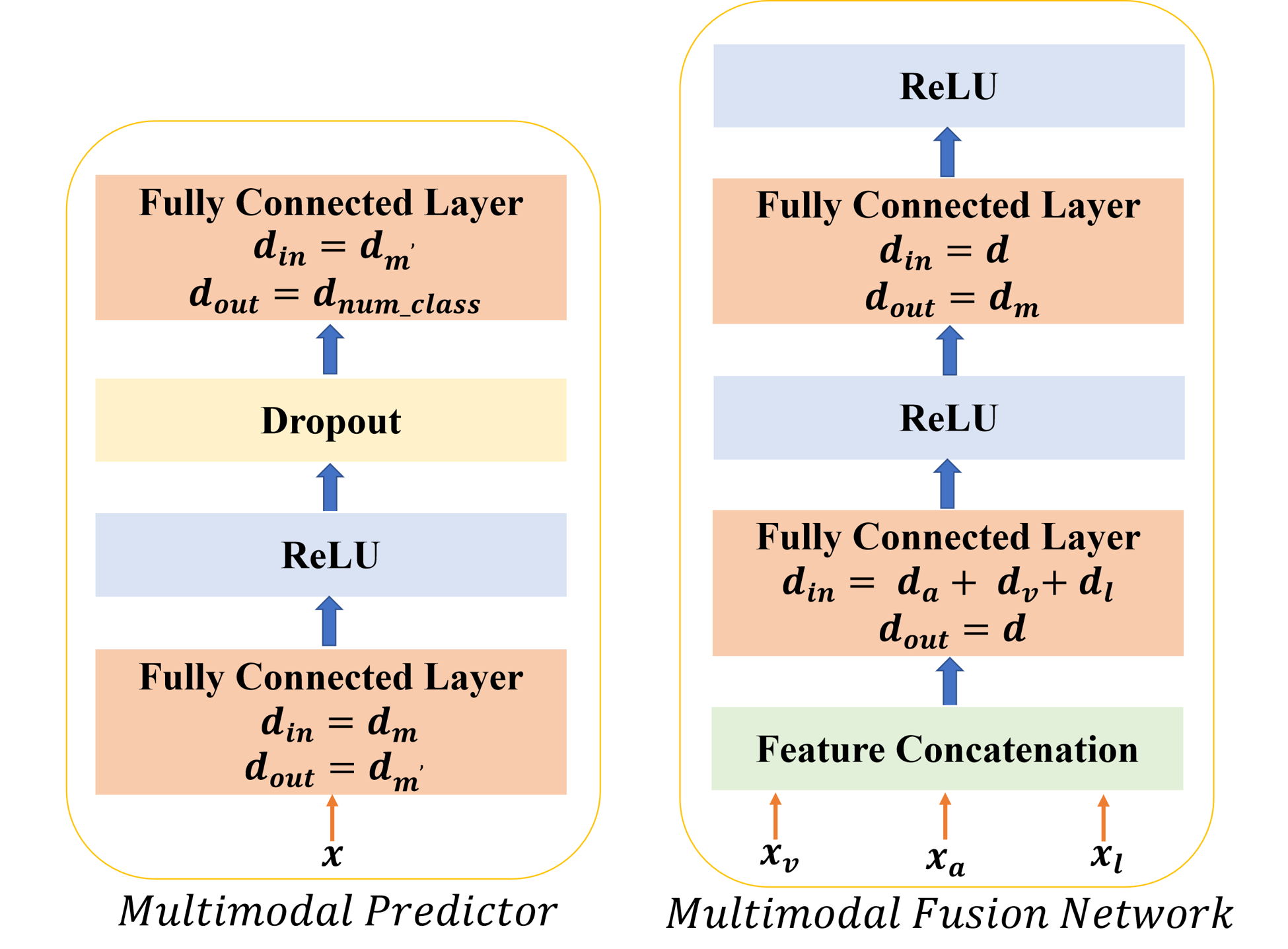}
\caption{The structures of the multimodal fusion network and predictor used in ImIBR.}
\label{fig:structure}
\end{figure}

\section{F Training Protocols}

We randomly mask modalities during training to simulate missing inputs. This serves as data augmentation and IB terms help generate realistic samples. We evaluate a variant without masking, performing much worse, results are shown in Table \ref{tab:mosi_mask_ablation}. As shown in the results, omitting the masking strategy for data augmentation during complete-modality training causes ACC7 and ACC2 to drop by 4.0\% and 2.5\%, respectively. This indicates that our masking strategy enables the model to learn more effective representations, thereby enhancing overall performance.

\begin{table}[t]
    \centering
    \small
    \resizebox{0.8\columnwidth}{!}{%
        \begin{tabular}{c|c|c|c}
            \noalign{\hrule height 1pt}
            \multirow{2}{*}{Model} & \multicolumn{3}{c}{CMU-MOSI} \\
            \cline{2-4}
                     & Acc7$\uparrow$ & Acc2$\uparrow$ & MAE$\downarrow$ \\
            \hline\hline
            W/O Mask & 46.7          & 88.0          & 0.634          \\
            \hline
            ImIBR    & \textbf{50.7} & \textbf{90.5} & \textbf{0.585} \\
            \noalign{\hrule height 1pt}
        \end{tabular}%
    }
    \caption{Effect of masking strategy during complete-modality training on CMU-MOSI. The best results are highlighted in \textbf{bold}.}
    \label{tab:mosi_mask_ablation}
\end{table}

\section{G Missing-Modality Settings}

\subsection{G.1 Setting under MAC Tasks}
For MAC tasks, we quantify modality missingness using the missing rate (MR). For a dataset containing $N$ samples with three modalities, let $a_i\in\{1,2,3\}$ denote the number of available modalities in sample $i$. The MR is defined as
\begin{equation}
\mathrm{MR}=1-\frac{\sum_{i=1}^{N}a_i}{3N}.
\label{eq:response_mr}
\end{equation}
We fix the training $MR=0.1$ for the experiments reported under the complete modality setting, fixed missing setting, and random missing setting. Specifically, within each epoch, approximately $80\%$ of mini-batches retain three modalities, $10\%$ have one modality masked, and $10\%$ have two modalities masked. For each masked mini-batch, the modality combination is
selected uniformly from the three possible choices. Samples within a
mini-batch share the same mask. When conversational context is used, masks
are sampled separately at each neighboring-utterance position.

\begin{table*}[t]
\centering
 \resizebox{1.8\columnwidth}{!}{\begin{tabular}{c|c|c|c|c|c}
  \noalign{\hrule height 1pt} 
     & CMU-MOSI & CMU-MOSEI & IEMOCAP & AVMNIST & MM-IMDb \\
 \hline
 \hline
 Loss Function  &  MSE & MSE & CE &  CE & CE \\
  Batch Size  &  32 & 32 &  32 & 64 & 128 \\
  Learning Rate  & 1e-3  & 1e-3 & 1e-5 &  1e-3 & 5e-4 \\
  Weight Decay  & 1e-5  & 1e-5 & 1e-5 &  1e-4 & 1e-4 \\
 $\mathcal{L}_{\text{recon}}$ Weight $\alpha$ & 0.6 & 0.2 & 0.8 &  0.4 & 0.5 \\
 $\mathcal{L}_{\text{IB}}$ Weight $\lambda$ & 0.7 & 0.1 & 0.1 &  0.2 & 0.8 \\
 $\mathcal{L}_{\text{InfoNCE}}$ Weight $\beta$ & 0.1 & 0.1 & 0.3 & 0.1 & 0.8 \\
  \noalign{\hrule height 1pt} 
 \end{tabular}}
  \caption{ \label{t2223}Hyperparameter Settings of ImIBR. MSE and CE denote mean square error and cross-entropy, respectively.}
\end{table*}%

\subsection{G.2 Setting under MGC and HDC Tasks}
For AVMNIST and MM-IMDb, computation in the bimodal setting is likewise conditioned on modality availability. We evaluate three scenarios: only the first modality is available, only the second modality is available, and both modalities are available.

\section{H Experimental Details}

We implement our ImIBR using the PyTorch framework on an NVIDIA RTX4090 GPU with CUDA version 13.0 and PyTorch version 2.2.1. The training of ImIBR is facilitated by the AdamW \cite{loshchilov2017decoupled} optimizer. Please refer to Table~\ref{t2223} for detailed information on the hyperparameter settings. Following previous works \cite{Gkoumas2021WhatMT,10224356}, we conduct a random grid search with fifty random iterations to search for optimal hyperparameters using the validation set, and save the hyperparameter setting that reaches the best performance. After the best hyperparameter setting is determined, we train the model again with the best hyperparameter setting for five times, and the final results are obtained by calculating the mean results of the five-time running.
The structures of the multimodal fusion network and predictor are shown in Fig~\ref{fig:structure}.

\section{I Additional Results}

\begin{table*}
\centering
\small
 \resizebox{1.99\columnwidth}{!}{\begin{tabular}{c|c|c|c|c|c|c|c|c|c|c|c}
  \noalign{\hrule height 1pt} 
   \cline{3-12}
 &  & \multicolumn{5}{c|}{CMU-MOSI} & \multicolumn{5}{c}{CMU-MOSEI}  \\
 \cline{3-12}
\multirow{-2}{*}{Model} & \multirow{-2}{*}{Venue} & Acc7$\uparrow$  & Acc2$\uparrow$ & F1$\uparrow$ & MAE$\downarrow$ & Corr$\uparrow$ & Acc7$\uparrow$  & Acc2$\uparrow$ & F1$\uparrow$ & MAE$\downarrow$ & Corr$\uparrow$\\
\hline \hline
    DMD \cite{li2023decoupled_cvpr} & CVPR 2023  & 44.9 & 84.3  &   84.3 & 0.726 & 0.788  &   52.8 &  84.6  &  84.6  & 0.538 & 0.768 \\
    ConFEDE~\cite{confede} & ACL 2023  & 43.3	&\underline{85.1}	&\underline{85.2}	& 0.728 	& 0.784  & 52.7	&\underline{85.7}	& \underline{85.6}	&0.538 	&\underline{0.772}  \\
    GLoMo \cite{GLoMo2024} & ACMMM 2024  & 45.6	& 84.9	&84.8	&0.734 	&0.778  & 52.3	& 85.6 & 85.5 &0.558 	&0.748  \\  
DLF$^\dagger$ \cite{wang2025dlf} & AAAI 2025   & \underline{47.1}  & \underline{85.1}  &  85.0  &  0.731 & 0.781  & \underline{53.9}  & 85.4  &  85.3 & \underline{0.536} & 0.764 \\
EMOE \cite{EMOE2025} & CVPR 2025  & 45.2  & 84.8  &  84.8  &  \underline{0.723} & \underline{0.790}  & 52.5  & 85.0  &  85.0 & 0.542 & 0.760 \\
 \hline
ImIBR & -   & \textbf{47.5}  &   \textbf{85.4} &  \textbf{85.3}  &  \textbf{0.711} & \textbf{0.794}  &  \textbf{55.1} &  \textbf{86.2} &   \textbf{86.2} & \textbf{0.516}  &  \textbf{0.784} \\
    \noalign{\hrule height 1pt} 
     \end{tabular}}
 \caption{ \label{tab:msa}The results on CMU-MOSI and CMU-MOSEI under Complete Modality setting, which adopt BERT \cite{bert} as the backbone of language network. The results marked by $^\dagger$ are taken from their original paper, and other results are derived from our experiments. The best results are highlighted, and runner-up results are indicated with underlines. 
 }
\end{table*}%

\subsection{I.1 Results on MSA Tasks}

As shown in Table \ref{tab:msa}, ImIBR achieves state-of-the-art performance on both CMU-MOSI and CMU-MOSEI under the complete modality setting. Notably, ImIBR employs BERT as the language encoder, while some recent methods utilize stronger pretrained language models such as DeBERTa. Despite this difference, ImIBR still consistently outperforms existing approaches across most metrics, demonstrating the effectiveness of the proposed framework beyond the advantage of language representation.
Compared with EMOE \cite{EMOE2025}, which achieves competitive performance through enhanced multimodal representation learning, ImIBR improves Acc2 by 0.6\% and reduces MAE from 0.723 to 0.711 on CMU-MOSI. This improvement demonstrates that simply exploiting multimodal interactions is insufficient, as multimodal representations may still contain redundant or modality-specific information that is irrelevant to sentiment prediction. In contrast, ImIBR explicitly introduces an inter-modal information bottleneck to regulate information transfer among modalities, encouraging the model to preserve task-relevant semantic information while suppressing redundant cross-modal noise.
The superior performance also benefits from the proposed minimal sufficient information representation. Instead of directly aggregating multimodal features, ImIBR learns modality-specific information vectors guided by the dual mutual information constraint, which maximizes the dependency with the target modality while minimizing irrelevant information from other modalities. Such a mechanism enables the model to capture more discriminative cross-modal relationships and improves sentiment prediction even when all modalities are available.
Moreover, although complete modality information is provided in this setting, modality heterogeneity still introduces redundant and inconsistent information during multimodal fusion. ImIBR effectively alleviates this issue by filtering unnecessary information through the information bottleneck principle, leading to more compact and robust multimodal representations. These results verify that the effectiveness of ImIBR does not solely rely on missing-modality reconstruction, but also originates from its ability to learn high-quality inter-modal representations for general multimodal understanding.

\subsection{I.2 Results on MER Tasks}

As shown in Table \ref{tab:iemocap}, ImIBR achieves state-of-the-art performance under the complete modality setting on the IEMOCAP dataset, obtaining 80.1\% WA and 80.1\% UA. Compared with existing approaches, ImIBR consistently demonstrates superior or comparable performance, indicating that the proposed inter-modal information bottleneck is beneficial not only for incomplete scenarios but also for standard multimodal learning.
Compared with MoMKE \cite{momke}, which achieves the previous best WA of 80.1\%, ImIBR obtains a higher UA of 80.1\%. This improvement can be attributed to the ability of ImIBR to learn compact and target-relevant inter-modal representations. Unlike methods that directly exploit multimodal features or transfer knowledge across modalities, ImIBR explicitly maximizes the information shared with the target modality while minimizing redundant information from other modalities. Such a dual mutual information constraint enables the model to preserve discriminative emotional cues while reducing modality-specific noise, leading to more balanced recognition across different emotion categories.
Moreover, although complete modality information is available in this setting, the learned representations in conventional multimodal models may still contain redundant or task-irrelevant information due to modality heterogeneity. ImIBR alleviates this issue by enforcing minimal sufficient representations through the information bottleneck principle, allowing the model to focus on the most informative cross-modal interactions. The consistent improvements demonstrate the effectiveness of the proposed information-guided representation learning strategy.

\begin{table}[htbp]
\normalsize
\centering
\resizebox{\columnwidth}{!}{
\begin{tabular}{l|c|c}
\hline
\multirow{2}{*}{Model} & \multicolumn{2}{c}{IEMOCAP} \\ 
\cline{2-3}
 & WA(\%)$\uparrow$ & UA(\%)$\uparrow$ \\ 
\hline \hline
TwoStageFT\cite{twostageft}       & 74.9        & 76.1       \\
AdaptiveMixup\cite{adaptivemixup}    & 75.4        & 76.0       \\
EmoAug\cite{emoaug}           & 72.7        & 73.8       \\
MoMKE\cite{momke}            & \textbf{80.1}       & \underline{80.0}       \\
APIN\cite{apin}             & 77.8        & 78.2       \\
IAM\cite{iam}              & 74.8        & 75.6       \\
Gate$\text{M}^2$Former\cite{GateM2Former}     & 76.0        & 77.4       \\
SeeNet\cite{seenet}           & 78.5        & 79.6       \\
CyIN\cite{lincyin}           & 78.7        & 78.9       \\
\hline
\textbf{ImIBR}              & \textbf{80.1}        & \textbf{80.1}     \\
\hline
\end{tabular}
}
\caption{The results under complete modality on IEMOCAP dataset. The best results are in \textbf{bold}, and runner-up results are \underline{underlined}.}
\label{tab:iemocap}
\end{table}

\subsection{I.3 Results under Random Missing Setting}

As shown in Table \ref{tab:random_result}, ImIBR consistently achieves the best performance across all missing rates on MOSI, MOSEI, and IEMOCAP datasets, demonstrating its robustness under diverse incomplete multimodal scenarios. Specifically, on CMU-MOSI, ImIBR achieves an average Acc2 of 80.9\%, outperforming the previous best method TMDC by 2.5\%. Similarly, on CMU-MOSEI, ImIBR obtains an average Acc2 of 84.1\%, surpassing TMDC by 2.5\%. On IEMOCAP, ImIBR improves the average WA from 74.0\% to 76.3\% compared with TMDC. Moreover, the performance advantage remains consistent as the missing rate increases, indicating that ImIBR can effectively preserve task-relevant information even under severe modality degradation.

Compared with TMDC, which mainly focuses on learning robust representations across different missing patterns, ImIBR explicitly models the information transfer process between observed and missing modalities. By constructing modality-specific information vectors, ImIBR extracts the information required for recovering each missing modality rather than directly propagating all available modality features. Furthermore, the dual mutual information constraint encourages these vectors to retain sufficient information from the target missing modality while suppressing redundant and irrelevant information from other modalities. This enables ImIBR to learn cleaner and more transferable representations, leading to superior performance under high missing rates.

For example, on CMU-MOSEI, when the missing rate increases from 0.1 to 0.7, TMDC's Acc2 decreases from 86.2\% to 77.4\%, while ImIBR only decreases from 87.0\% to 81.3\%. This smaller performance degradation demonstrates that the learned information representations in ImIBR remain effective even when available modalities become increasingly incomplete. This benefit stems from the proposed information bottleneck mechanism, which filters out modality-specific noise and preserves compact semantic information that is more robust to missing modalities.

Furthermore, unlike reconstruction-based approaches that may introduce redundant or inaccurate information during modality completion, ImIBR employs a Query Transformer-based reconstructor to adaptively aggregate target-related information vectors. This allows the reconstructed representations to focus on task-relevant semantics rather than attempting to recover all modality details. The consistent improvements across different datasets and missing patterns validate the effectiveness of the proposed inter-modal information bottleneck framework for robust multimodal learning.

\begin{table*}[t]
\centering
\resizebox{\textwidth}{!}{
\begin{tabular}{@{}ccccccccccc}
\hline
\multirow{2.5}{*}{Models} & \multicolumn{7}{c}{\textbf{Missing Rate}} \\
\cmidrule(r){2-9}
& 0.1 & 0.2 & 0.3 & 0.4 & 0.5 & 0.6 & 0.7 & Avg. \\
\hline
\hline
\multicolumn{8}{c}{\textbf{Results on MOSI}} \\ 
\hline
& ACC2/F1/ACC7 & ACC2/F1/ACC7 & ACC2/F1/ACC7 & ACC2/F1/ACC7 & ACC2/F1/ACC7 & ACC2/F1/ACC7 & ACC2/F1/ACC7 & ACC2/F1/ACC7 \\
\hline
GCNet & 82.4/82.2/41.9 & 79.6/79.3/38.9 & 76.7/76.5/35.9 & 73.6/73.2/33.0 & 70.4/69.9/30.1 & 67.3/66.7/27.2 & 65.3/64.6/25.3 & 73.6/73.2/33.2 \\
IMDer & 83.3/83.2/43.0 & 80.9/80.8/40.7 & 78.5/78.4/38.4 & 76.0/75.9/36.0 & 73.5/73.4/33.6 & 71.0/70.9/31.2 & 69.4/69.2/29.7 & 76.1/76.0/36.1 \\
LNLN & 81.1/82.0/42.0 & 78.0/79.5/39.5 & 74.8/77.0/36.9 & 71.6/74.4/34.3 & 68.4/71.8/31.7 & 65.2/69.2/29.0 & 63.1/67.5/27.3 & 71.7/74.5/34.4 \\
EUAR & 84.1/84.1/43.8 & 81.9/81.9/41.5 & 79.8/79.7/39.2 & 77.4/77.3/36.9 & 75.1/74.9/34.7 & 72.8/72.6/32.5 & 71.3/71.1/31.0 & 77.5/77.4/37.1 \\
MoMKE & 85.5/85.2/\na & 82.9/82.6/\na & 80.3/79.9/\na & 77.8/77.0/\na & 75.3/74.2/\na & 72.8/71.3/\na & 71.1/69.5/\na & 77.9/77.1/\na \\
TMDC  & 85.8/85.7/\na & 83.3/83.1/\na & 80.9/80.6/\na & 78.3/77.9/\na & 75.7/75.2/\na & 73.2/72.5/\na & 71.5/70.8/\na & 78.4/78.0/\na \\
\hline
\textbf{ImIBR} & \textbf{88.1/88.1/47.7} & \textbf{85.7/85.7/45.0} & \textbf{83.3/83.2/42.3} & \textbf{80.8/80.8/39.3} & \textbf{78.4/78.4/36.4} & \textbf{76.0/75.9/33.4} & \textbf{74.3/74.3/31.5} & \textbf{80.9/80.9/39.4} \\
\hline
\hline
\multicolumn{8}{c}{\textbf{Results on MOSEI}} \\ 
\hline
& ACC2/F1/ACC7 & ACC2/F1/ACC7 & ACC2/F1/ACC7 & ACC2/F1/ACC7 & ACC2/F1/ACC7 & ACC2/F1/ACC7 & ACC2/F1/ACC7 & ACC2/F1/ACC7 \\
\hline
GCNet & 82.8/82.5/50.5 & 80.3/79.8/49.5 & 77.9/77.2/48.4 & 75.3/74.8/47.4 & 72.7/72.4/46.4 & 70.1/70.0/45.4 & 68.4/68.4/44.7 & 75.3/75.0/47.5 \\
IMDer & 83.0/82.8/52.2 & 80.9/80.6/51.1 & 78.8/78.3/49.9 & 76.6/75.9/48.8 & 74.4/73.5/47.6 & 72.2/71.1/46.4 & 70.7/69.6/45.6 & 76.6/76.0/48.8 \\
LNLN & 82.0/83.8/49.3 & 79.9/83.0/47.9 & 77.7/82.3/46.5 & 75.6/81.6/45.0 & 73.5/80.8/43.5 & 71.4/\textbf{80.1/}42.0 & 70.0/\textbf{79.6/}41.1 & 75.7/81.6/45.1 \\
EUAR & 84.4/84.0/53.5 & 82.2/81.7/52.0 & 80.0/79.3/50.6 & 77.8/76.9/49.3 & 75.7/74.4/47.9 & 73.5/72.0/46.6 & 72.0/70.4/45.6 & 77.9/77.0/49.4 \\
MoMKE & 85.6/85.4/\na & 84.0/83.7/\na & 82.4/82.1/\na & 80.8/80.4/\na & 79.1/78.7/\na & 77.5/77.0/\na & 76.4/75.9/\na & 80.8/80.4/\na \\
TMDC  & 86.2/86.0/\na & 84.7/84.4/\na & 83.2/82.8/\na & 81.6/81.1/\na & 80.0/79.4/\na & 78.4/77.7/\na & 77.4/76.6/\na & 81.6/81.1/\na \\
\hline
\textbf{ImIBR} & \textbf{87.0/86.9/54.7} & \textbf{86.0/85.9/53.4} & \textbf{85.1/84.8/52.2} & \textbf{84.0/83.7/50.8} & \textbf{83.0/82.6/49.5} & \textbf{82.0/81.5/48.2} & \textbf{81.3/80.8/47.3} & \textbf{84.1/83.7/50.9} \\
\hline
\hline
\multicolumn{8}{c}{\textbf{Results on IEMOCAP}} \\ 
\hline
& WA/UA & WA/UA & WA/UA & WA/UA & WA/UA & WA/UA & WA/UA & WA/UA \\
\hline
MMIN & 72.9/73.4 & 70.7/71.4 & 68.6/69.4 & 65.8/66.7 & 63.0/63.9 & 60.2/61.1 & 58.6/59.5 & 65.7/66.5 \\
IF-MMIN & 73.8/74.0 & 71.4/71.6 & 69.1/69.3 & 66.0/65.9 & 62.9/62.5 & 59.8/59.2 & 58.0/57.3 & 65.8/65.7 \\
MRAN & 72.8/72.7 & 70.6/70.5 & 68.4/68.4 & 65.5/65.4 & 62.6/62.4 & 59.7/59.5 & 58.0/57.7 & 65.4/65.2 \\
CIF-MMIN & 74.3/75.1 & 72.0/72.8 & 69.7/70.5 & 66.8/67.5 & 63.9/64.5 & 60.9/61.5 & 59.2/59.7 & 66.7/67.3 \\
ADMC & 75.6/77.6 & 73.8/75.8 & 72.1/73.9 & 69.7/71.2 & 67.3/68.5 & 64.9/65.8 & 63.5/64.3 & 69.5/71.0 \\
MoMKE & 78.5/78.3 & 77.0/76.6 & 75.4/75.0 & 73.6/73.1 & 71.8/71.2 & 70.0/69.4 & 68.9/68.2 & 73.6/73.1 \\
TMDC  & 78.9/79.1 & 77.4/77.4 & 75.8/75.8 & 74.0/73.7 & 72.2/71.7 & 70.3/69.6 & 69.2/68.4 & 74.0/73.7 \\
\hline
\textbf{ImIBR} & \textbf{79.1/79.0} & \textbf{78.2/78.0} & \textbf{77.2/77.0} & \textbf{76.3/76.0} & \textbf{75.4/75.0} & \textbf{74.4/74.0} & \textbf{73.8/73.3} & \textbf{76.3/76.0} \\
\hline
\end{tabular}
}
\caption{Comparison with baselines under the random missing setting. The best results are highlighted in \textbf{bold}.}
\label{tab:random_result}
\end{table*}

\subsection{I.4 Results under the Partial-Feature Missing Setting}

Table~\ref{tab:mosi_parameter_analysis} evaluates the performance of ImIBR under the partial-feature missing setting across missing rates of 0.2, 0.5, 0.7 and 0.9 on CMU-MOSI. Remarkably, ImIBR maintains highly stable performance even as the missing rate increases substantially. Specifically, Acc2 and F1 remain consistently high between 88.6\% and 90.1\%, while MAE and Corr stay tightly bounded within 0.601 to 0.634 and 0.857 to 0.865, respectively. Notably, Acc7 even reaches 50.1\% at a missing rate of 0.9. These results demonstrate that ImIBR effectively reconstructs and leverages incomplete modality features, exhibiting strong robustness against severe feature missingness.

\begin{table}[t]
    \centering
    \small
    \resizebox{0.99\columnwidth}{!}{%
        \begin{tabular}{c|c|c|c|c|c}
            \noalign{\hrule height 1pt}
            \multirow{2}{*}{\textbf{Missing Rate}}
                & \multicolumn{5}{c}{CMU-MOSI} \\
            \cline{2-6}
                & Acc7$\uparrow$ & Acc2$\uparrow$ & F1$\uparrow$
                & MAE$\downarrow$ & Corr$\uparrow$ \\
            \hline\hline
            0.2 & 48.1 & \textbf{90.1} & \textbf{90.1}
                & 0.634 & 0.858 \\
            0.5 & 49.6 & 89.2 & 89.1
                & \textbf{0.601} & \textbf{0.865} \\
            0.7 & 49.0 & 89.9 & 89.9
                & 0.624 & 0.857 \\
            0.9 & \textbf{50.1} & 88.6 & 88.6
                & 0.616 & 0.861 \\
            \noalign{\hrule height 1pt}
        \end{tabular}%
    }
    \caption{Performance of ImIBR under the partial-feature missing setting across different missing rates on CMU-MOSI. The best results are highlighted in \textbf{bold}.}
    \label{tab:mosi_parameter_analysis}
\end{table}

\subsection{I.5 Reconstruction Quality and Noise Robustness}

\begin{table}[t]
    \centering
    \small
    \resizebox{0.99\columnwidth}{!}{%
        \begin{tabular}{c|c|c|c|c|c|c}
            \noalign{\hrule height 1pt}
            \multirow{2}{*}{\textbf{Model}}
                & \multicolumn{3}{c|}{CMU-MOSI}
                & \multicolumn{3}{c}{CMU-MOSEI} \\
            \cline{2-7}
                & Text & Visual & Acoustic & Text & Visual & Acoustic \\
            \hline\hline
            Noise               & 0.6960 & 0.4150 & 0.0098 & 0.7061 & 0.2088 & 0.0108 \\
            W/O $L_{\mathrm{IB}}$  & 0.7850 & 0.4730 & 0.0110  & 0.7948 & 0.3494 & 0.0119 \\
            \hline
            ImIBR                 & 0.6980 & 0.3970 & 0.0092 & 0.7095 & 0.2070  & 0.0100 \\
            \noalign{\hrule height 1pt}
        \end{tabular}%
    }
    \caption{MSE between reconstructed and ground-truth representations under the Noise and w/o $L_{\mathrm{IB}}$ settings on CMU-MOSI and CMU-MOSEI.}
    \label{tab:modality_results}
\end{table}

To directly assess feature reconstruction quality, Table~\ref{tab:modality_results} reports MSE between reconstructed and ground-truth representations on CMU-MOSI and CMU-MOSEI. Compared with w/o $L_{\mathrm{IB}}$, ImIBR consistently reduces reconstruction MSE across all three modalities on both datasets. For instance, lowering Text MSE from 0.7850 to 0.6980 on CMU-MOSI and Visual MSE from 0.3494 to 0.2070 on CMU-MOSEI. This confirms that the IB regularization $L_{\mathrm{IB}}$ suppresses redundant information and yields more faithful modality reconstructions. Furthermore, under the Noise setting, ImIBR exhibits only marginal MSE increases on Visual and Acoustic while remaining virtually unchanged on Text, still outperforming w/o $L_{\mathrm{IB}}$ by a clear margin, which highlights its strong robustness to noise perturbations.

\subsection{I.6 Ablation Study under Single-Modality Removal}

Table~\ref{tab:mosi_ib_ablation} compares the Acc2 performance of ImIBR and w/o $L_{\mathrm{IB}}$ on CMU-MOSI when individually removing the Text, Visual, or Acoustic modality. Across all three single-modality missing scenarios, incorporating $L_{\mathrm{IB}}$ yields substantial improvements, boosting Acc2 by 3.5\% (63.6\% to 67.1\%) when Text is missing, 4.0\% (86.4\% to 90.4\%) when Visual is missing, and 2.4\% (87.7\% to 90.1\%) when Acoustic is missing. While removing Text causes the largest absolute drop due to the dominant role of linguistic cues in sentiment analysis, ImIBR consistently mitigates performance degradation across every modality. Together with Table~\ref{tab:modality_results}, these findings confirm that $L_{\mathrm{IB}}$ enhances reconstruction fidelity and translates directly into stronger downstream classification accuracy.

\begin{table}[t]
    \centering
    \small
    \resizebox{0.9\columnwidth}{!}{%
        \begin{tabular}{c|c|c|c}
            \noalign{\hrule height 1pt}
            \multirow{2}{*}{\textbf{Model}} & \multicolumn{3}{c}{CMU-MOSI} \\
            \cline{2-4}
                & Text & Visual & Acoustic \\
            \hline\hline
            W/O $L_{\mathrm{IB}}$ & 63.6 & 86.4 & 87.7 \\
            \hline
            ImIBR & \textbf{67.1} & \textbf{90.4} & \textbf{90.1} \\
            \noalign{\hrule height 1pt}
        \end{tabular}%
    }
    \caption{Acc2 under the w/o $L_{\mathrm{IB}}$ setting with individual removal of the Text, Visual, and Acoustic modalities. The best results are highlighted in \textbf{bold}.}
    \label{tab:mosi_ib_ablation}
\end{table}

\subsection{I.7 Stability Analysis across Multiple Random Seeds}

To evaluate training stability and reproducibility, Table~\ref{tab:imibr_mosi_std} reports the standard deviations of ImIBR across 5 random seeds on CMU-MOSI. ImIBR achieves consistently low variance across all evaluation metrics, with std of only 0.68 for Acc7, 0.34 for both Acc2 and F1, 0.01 for MAE, and 0.004 for Corr. These small fluctuations demonstrate that ImIBR is insensitive to random initialization and delivers stable, reliable performance across repeated runs.

\begin{table}[t]
    \centering
    \small
    \resizebox{0.99\columnwidth}{!}{%
        \begin{tabular}{c|c|c|c|c|c}
            \noalign{\hrule height 1pt}
            \multirow{2}{*}{\textbf{Model}} & \multicolumn{5}{c}{CMU-MOSI} \\
            \cline{2-6}
                  & Acc7$\uparrow$ & Acc2$\uparrow$ & F1$\uparrow$
                  & MAE$\downarrow$ & Corr$\uparrow$ \\
            \hline\hline
            ImIBR & 0.68 & 0.34 & 0.34 & 0.01 & 0.004 \\
            \noalign{\hrule height 1pt}
        \end{tabular}%
    }
    \caption{Standard deviation (std) of ImIBR on CMU-MOSI across 5 random seeds.}
    \label{tab:imibr_mosi_std}
\end{table}

\subsection{I.8 Computational Efficiency Analysis}

Table~\ref{tab:cyin_imibr_efficiency} compares the computational cost (GFLOPs) and parameter count of ImIBR and CyIN on MM-IMDb and AVMNIST. ImIBR requires fewer GFLOPs than CyIN on both datasets, reducing computational cost by 20.2\% on MM-IMDb and by 18.0\% on AVMNIST. In terms of model size, ImIBR reduces the parameter count by 9.5\% on MM-IMDb (5.5338M vs.\ 6.1178M), while incurring only a slight 2.7\% increase on AVMNIST (3.5805M vs.\ 3.4855M). Overall, ImIBR achieves notably higher computational efficiency with comparable or fewer parameters, demonstrating favorable scalability for practical deployment.

\begin{table}[t]
    \centering
    \small
    \resizebox{0.99\columnwidth}{!}{%
        \begin{tabular}{c|c|c|c|c}
            \noalign{\hrule height 1pt}
            \multirow{2}{*}{\textbf{Model}}
                & \multicolumn{2}{c|}{MM-IMDb}
                & \multicolumn{2}{c}{AVMNIST} \\
            \cline{2-5}
                & GFLOPs$\downarrow$ & Params (M)$\downarrow$
                & GFLOPs$\downarrow$ & Params (M)$\downarrow$ \\
            \hline\hline
            CyIN  & 1.7774          & 6.1178
                  & 0.5582          & \textbf{3.4855} \\
            \hline
            ImIBR & \textbf{1.4184} & \textbf{5.5338}
                  & \textbf{0.4580}  & 3.5805 \\
            \noalign{\hrule height 1pt}
        \end{tabular}%
    }
    \caption{Computational cost (GFLOPs) and parameter count (in millions)
             of CyIN and ImIBR on MM-IMDb and AVMNIST.
             The lower value in each column is shown in bold.}
    \label{tab:cyin_imibr_efficiency}
\end{table}

\section{J Baselines}

\textbf{The baselines under the fixed missing setting and random missing setting include:}

(1) \textbf{Graph Complete Network (GCNet)} \cite{gcnet}: 
GCNet addresses the missing modality problem in conversational scenarios by combining Speaker GNN and Temporal GNN to capture speaker-level and temporal dependencies. 
It simultaneously optimizes modality reconstruction and classification objectives, allowing effective utilization of both complete and incomplete multimodal samples.

(2) \textbf{Incomplete Multimodality-Diffused Emotion Recognition (IMDer)} \cite{imder}: 
IMDer employs a score-based diffusion framework to reconstruct absent modalities by gradually transforming Gaussian noise into modality-specific feature distributions. 
During the reconstruction process, the available modalities are used as conditional guidance to preserve semantic consistency and cross-modal alignment.

(3) \textbf{Two-stage Modality Denoising and Complementation (TMDC)} \cite{zhuang2025tmdc}: 
TMDC adopts a two-phase training strategy. 
In the first phase, an intra-modality denoising procedure is introduced to extract robust modality-specific and shared representations from complete multimodal data. 
In the second phase, an inter-modality complementation mechanism utilizes the learned representations to recover missing modalities through cross-modal information compensation.

(4) \textbf{Mixture of Modality Knowledge Experts (MoMKE)} \cite{momke}: 
MoMKE follows a two-stage optimization paradigm, where unimodal experts are initially trained separately and subsequently optimized together with unimodal and fused representations. 
A Soft Router is further developed to adaptively combine different representations, facilitating flexible and informative multimodal learning in incomplete modality scenarios.

(5) \textbf{Language-dominated Noise-resistant Learning Network (LNLN)} \cite{lnln}: 
LNLN is designed to handle different levels of modality missing through three key components. 
The Dominant Modality Correction (DMC) module improves the representation quality of the dominant modality; the Dominant Modality-based Multimodal Learning (DMML) module performs multimodal fusion and prediction; and the reconstruction module restores missing information to reduce the influence of noise on the dominant modality.

(6) \textbf{Enhanced Experts with Uncertainty-Aware Routing (EUAR)} \cite{euar}: 
EUAR introduces three major components to achieve robust incomplete multimodal learning. 
First, modality experts project samples into multidimensional Gaussian distributions, where the variance reflects uncertainty and the mean provides noise-reduced representations. 
Second, a Mixture-of-Experts (MoE) architecture adaptively selects suitable experts according to sample characteristics. 
Third, an uncertainty-aware dynamic routing strategy is incorporated during training, enabling samples to be assigned to experts with higher reliability.

\textbf{The additional baselines for MSA include:}

(1) \textbf{Multimodal Boosting} \cite{10224356}: 
This method introduces a boosting-inspired ensemble framework that combines multiple base learners, with each learner responsible for capturing different feature dimensions of multimodal inputs. 
Moreover, a contribution learning module is designed to adaptively estimate the contribution and noise characteristics of individual base learners.

(2) Complete Multimodal Information Bottleneck (\textbf{C-MIB}) \cite{MIB}: 
Following the information bottleneck theory, C-MIB provides a baseline framework for robust multimodal learning by reducing redundant information and suppressing noise contained in both unimodal and multimodal representations.

(3) Information-Theoretic Hierarchical Perception (\textbf{ITHP}) \cite{ithp}: 
ITHP adopts an information bottleneck-based hierarchical perception strategy, where one modality is regarded as the primary information source and the remaining modalities serve as auxiliary detectors. 
Through this hierarchical information pathway, the method progressively filters irrelevant information and improves representation quality.

(4) Disentangled-Language-Focused Model (\textbf{DLF}) \cite{wang2025dlf}: 
DLF introduces a feature disentanglement mechanism to divide multimodal representations into shared and modality-specific components. 
The disentangled features are optimized with four geometric constraints to reduce redundancy and enhance language-related information. 
Furthermore, a language-oriented attractor is proposed to enrich language representations by incorporating complementary information from other modalities.

(5) Gradient and Structure Consistency (\textbf{GSCon}) \cite{shi2025gradient}: 
GSCon develops two consistency-based strategies for multimodal optimization. 
The first aligns gradient directions among different modalities to achieve more balanced training convergence, while the second maintains the spatial relationships of multimodal samples to alleviate noise introduced during cross-modal interactions.

(6) \textbf{Diffusion Bridge} \cite{lee2025diffusion}: 
This method addresses the modality discrepancy problem by utilizing denoising diffusion probabilistic models to establish a direct connection between heterogeneous modalities.

(7) Enhanced Dynamic Emotion Experts (\textbf{EMOE}) \cite{EMOE2025}: 
EMOE constructs a mixture-of-modality-experts architecture that dynamically determines modality contributions according to input characteristics. 
Meanwhile, a unimodal distillation strategy is incorporated to retain the discriminative capability of individual modalities within the fused representation.

(8) Contrastive FEature DEcomposition (\textbf{ConFEDE})~\cite{confede}: 
ConFEDE improves multimodal representation learning by jointly exploiting contrastive learning and contrastive feature decomposition, enabling more effective separation and utilization of multimodal information.

(9) Global-Local Modal Fusion (\textbf{GLoMo}) \cite{GLoMo2024}: 
GLoMo employs modality-specific mixture-of-experts modules to adaptively fuse local modality representations, thereby enhancing the ability to capture fine-grained sentiment-related information from diverse modalities.

(10) Decoupled Multimodal Distillation (\textbf{DMD}) \cite{li2023decoupled_cvpr}: 
DMD enables adaptive cross-modal knowledge transfer by decomposing unimodal representations into modality-independent and modality-specific subspaces. 
A dedicated graph distillation module is then applied to effectively exploit knowledge from each separated representation space.

(11) DecAlign \cite{qian2026decalign}: DecAlign disentangles shared and modality-specific representations and performs hierarchical cross-modal alignment to improve semantic consistency and preserve modality heterogeneity.

(12) PMRL \cite{liu2026principled}: PMRL achieves anchor-free multimodal representation alignment by optimizing singular-value-based objectives to learn a unified and stable multimodal embedding space.

(13) Cyclic INformative Learning framework (\textbf{CyIN}) \cite{lincyin}: CyIN reconstructs missing latent representations through reconstruction and cycle-consistency objectives.

\textbf{The additional baselines for MER include:}

(1) \textbf{Two-stage Finetuning (TwoStageFT)} \cite{twostageft}: 
TwoStageFT introduces a two-phase fine-tuning strategy, where a self-supervised learning (SSL) model is first pre-trained with automatic speech recognition (ASR) objectives. 
This stage aims to acquire rich linguistic representations and alleviate the gradient conflict issue commonly encountered in traditional multi-task optimization.

(2) \textbf{AdaptiveMixup} \cite{adaptivemixup}: 
AdaptiveMixup incorporates two main improvements for speech emotion recognition (SER). 
First, it enhances the HuBERT-based self-attention architecture to obtain more discriminative emotional representations. 
Second, it proposes a label-aware adaptive mixup strategy, which further boosts SER performance by generating more effective training samples.

(3) \textbf{EmoAug} \cite{emoaug}: 
EmoAug adopts a dual-stream encoding framework consisting of a semantic encoder and a paralinguistic encoder to separately capture linguistic and non-linguistic speech information. 
Based on these two complementary representations, a decoder is employed to reconstruct speech signals in an unsupervised learning manner.

(4) \textbf{Individual-aware Attention Modulation (IAM)} \cite{iam}: 
IAM utilizes a meta-learning mechanism to derive modulation parameters from individual-specific characteristics. 
These parameters are subsequently applied to adjust the base model, enabling the transformation from a shared emotional representation space to a personalized emotion representation space.

(5) \textbf{Gate$\text{M}^2$Former} \cite{GateM2Former}: 
Gate$\text{M}^2$Former introduces a gating strategy to coordinate MoME and MixMoE. 
MoME is designed to capture modality-specific representations, while MixMoE focuses on modeling cross-modal alignment and latent interactions among modalities. 
The gating module selects informative representations from pre-trained models to provide guidance for effective feature learning in both components.

(6) \textbf{Soft Emotion Expert Network (SeeNet)} \cite{seenet}: 
SeeNet is composed of three major components: a pre-trained backbone, an auxiliary soft emotion expert (SEE) module, and an energy-based mixup (EBM) augmentation module. 
The combination of the pre-trained model and EBM module helps overcome the limitation of insufficient labeled data, thereby improving recognition accuracy and enhancing model robustness.

\textbf{The baselines for MGC and HDC include:}

(1) \textbf{U-HVED} \cite{dorent2019hetero}: 
U-HVED models missing-modality learning within a hetero-modal variational encoder-decoder framework, where modality completion and downstream prediction are jointly optimized. 
It is adopted as a representative baseline based on latent distribution modeling for modality recovery.

(2) \textbf{MaM} \cite{zeng2024missing}: 
MaM regards missing modalities as masked inputs and performs cross-modal feature reconstruction under arbitrary modality subset configurations. 
It serves as a representative reconstruction approach based on modality masking strategies.

(3) \textbf{IM-Fuse} \cite{pipoli2025fuse}: 
IM-Fuse proposes a Mamba-based fusion module for brain tumor segmentation with incomplete modalities. 
It is considered as a recent fusion-driven baseline designed to handle arbitrary modality missing patterns.

(4) \textbf{SimMLM} \cite{li2025simmlm}: 
SimMLM develops a dynamic mixture-of-modality-experts architecture and introduces a More vs. Fewer (MoFe) ranking loss to encourage consistent or enhanced performance when additional modalities are available. 
It is included as a recent general-purpose missing-modality framework and has been evaluated across both segmentation and classification scenarios.

\end{document}